\pdfoutput=1
\documentclass[11pt]{article}
\usepackage[margin=1in]{geometry}
\usepackage[T1]{fontenc}
\usepackage{lmodern}
\usepackage{microtype}
\usepackage{amsmath,amssymb}
\usepackage{booktabs}
\usepackage{graphicx}
\usepackage{xcolor}
\usepackage[font=small,labelfont=bf]{caption}
\usepackage{pgfplots}
\pgfplotsset{compat=1.18}
\usepgfplotslibrary{groupplots,fillbetween}
\usetikzlibrary{positioning,arrows.meta,calc,decorations.pathreplacing}
\usepackage[section]{placeins}
\usepackage[numbers,sort&compress]{natbib}
\usepackage[hidelinks]{hyperref}

\definecolor{ink}{HTML}{0B0B0B}
\definecolor{mute}{HTML}{52514E}
\definecolor{ramp1}{HTML}{6DA7EC}
\definecolor{ramp2}{HTML}{2A78D6}
\definecolor{ramp3}{HTML}{104281}
\definecolor{cat1}{HTML}{2A78D6}
\definecolor{cat2}{HTML}{EB6834}
\definecolor{cat3}{HTML}{1BAF7A}

\DeclareRobustCommand{\ingram}{\mbox{In-gram}}
\title{\ingram{}: In-Context N-gram Memory for Hybrid Language Models with Fewer Attention Layers}
\author{Keston Aquino-Michaels\\ No Way Labs\\ {\small\url{https://github.com/no-way-labs/in-gram}}}
\date{}

\begin{document}
\maketitle

\begin{abstract}
Recent open hybrid language models mix linear-attention and softmax-attention layers at ratios
up to 7:1, yet the remaining softmax-attention caches still grow linearly with context length. One
role of softmax attention is to recall earlier text verbatim. In 16k-token software-agent
trajectories, copying the continuation of the longest earlier match predicts 78.8\% of next tokens.
We introduce In-Context N-gram Memory (\ingram{}), a memory layer in which each occurrence of an
$N$-gram writes a learned note into a session slot addressed by its hash, and later occurrences read
that slot at constant cost per token.
Trained end to end on 1.31B tokens of 16k-token SWE-rebench trajectories, a 30.7M-parameter 7:1
hybrid with one \ingram{} placement reaches 0.4335 nats per token against 0.4443 for a
parameter-matched 30.4M 3:1 hybrid (and 0.4683 for a 7:1 hybrid without it), with 38.5\% less
session state. Adding a second placement and canonical JSON-unescaped byte cues (31.2M parameters)
lowers held-out loss to 0.4297 nats, improves every token category including novel tokens and older
rebindings, and raises 64k-token verbatim code copy from 49.2\% to 83.9\% and 64k multi-key
retrieval from 15.3\% to 68.5\%. Under 94\% SnapKV eviction on the remaining softmax-attention
layer, this model loses 0.0087 nats (against 0.1045 for the 3:1 hybrid) and achieves lower loss
than the uncompressed 32.0~MiB 3:1 hybrid at 10.5~MiB of total state. Across 128k-token sessions, a
single \ingram{} placement in our models uses six times less state than the cache of one
softmax-attention layer.
\end{abstract}

\section{Introduction}
\label{sec:intro}

The cache of a softmax-attention layer stores a key and a value for every token of the context
\citep{vaswani2017} and therefore grows linearly with context length. For a model shaped like
Kimi~K3.1~Pro, we estimate that the attention cache and index of a single 1M-token session occupy
32.3~GB of accelerator memory (Section~\ref{sec:serving}). Sparse attention reduces the portion of
the cache read at each decoding step while leaving cache size unchanged \citep{nemotron35}, and
inference-time eviction methods such as SnapKV \citep{li2024snapkv} cap cache length by retaining
only salient positions. Recent open hybrid models reduce cache size architecturally by mixing
softmax-attention layers with a larger number of linear-attention layers, whose recurrent state has
fixed size. Mistral~5~Nano combines 32 Gated DeltaProduct layers with 8 sparse softmax-attention
layers, and Mistral~5~Flash combines 40 with 12 \citep{mistral5}. Qwen3.8-Flash-Next retains
softmax attention in 12 of its 48 layers and uses Gated DeltaNet in the remainder
\citep{qwen38fn,qwen38fncard,yang2025gdn}. Kimi~K3.1~Pro has 69 layers of
Kimi Delta Attention and 24 of softmax attention \citep{kimik31,kimilinear}, Ling~3.1~Flash uses a
7:1 ratio \citep{ling31flash}, and GLM-5.3-Flash pairs three linear-attention layers with each
sparse-attention layer \citep{glm53flash}. MiniMax-M3.1-Flash uses sparse attention in every layer
with no linear-attention layer \citep{minimaxm31flash}.

One role of the remaining softmax-attention layers is exact retrieval of earlier tokens. The
Qwen3.8-Flash-Next report states that these layers retain direct token-level retrieval that finite-state
recurrent memory does not reproduce \citep{qwen38fn}, and the GLM-5.3-Flash announcement assigns
local dependencies to linear attention and global retrieval to sparse attention \citep{glm53flash}.
Software-agent trajectories repeat their own earlier text heavily: across 704 held-out SWE-rebench
trajectories, copying the continuation of the longest earlier match predicts 78.8\% of next tokens
in 16,384-token windows and 91.6\% beyond 128k tokens (Section~\ref{sec:repeats}). In our baselines, reducing softmax-attention layers from 3:1 to 7:1 lowers 16k multi-key retrieval
from 44.7\% to 22.8\%, and 94\% SnapKV eviction lowers the 3:1 hybrid from 48.8\% to 16.1\%
(Section~\ref{sec:results}).

Three existing mechanisms address $N$-gram statistics or sparse retrieval without softmax
attention, yet none solves in-context verbatim recall inside a hybrid backbone. Static hashed $N$-gram tables, as in Engram \citep{engram2026} and the 51B-parameter $N$-gram
embeddings of Qwen3.8-Flash-Next, store parametric corpus knowledge in fixed weights: they hold no
information from the current context, and on our repo-disjoint 1.31B-token runs adding a
25.5M--33.6M static table increases held-out novel-token loss by 0.020 to 0.044 nats while
lowering training loss (Section~\ref{sec:v2-main}). Inference-time cache language models \citep{kuhn1990,grave2017}
interpolate the output distribution with earlier token counts outside the model, without changing
internal hidden states or reducing the softmax-attention cache. Learned discrete hash memories
such as SimHash \citep{charikar2002simhash} avoid fixed surface keys, yet on verbatim-dense coding
trajectories they underperform exact surface addressing at matched capacity
(Section~\ref{sec:v2-simhash}).

\begin{figure}[t]
\centering
\resizebox{\textwidth}{!}{\begin{tikzpicture}[
  font=\footnotesize,
  >={Stealth[length=1.6mm]},
  blk/.style={draw=ink!55, line width=0.3pt, minimum width=1.6cm, minimum height=0.32cm, inner sep=0pt,
              font=\scriptsize},
  gdn/.style={blk, fill=ramp1!22},
  att/.style={blk, fill=cat2!55},
  ing/.style={blk, fill=cat3!55, minimum height=0.25cm},
  tok/.style={draw=ink!55, line width=0.3pt, minimum width=0.98cm, minimum height=0.45cm, inner sep=1pt,
              font=\ttfamily\scriptsize, text height=1.25ex, text depth=0.45ex},
  hid/.style={circle, draw=ink!60, line width=0.3pt, fill=ramp1!22, minimum size=0.3cm, inner sep=0pt},
  box/.style={draw=ink!60, line width=0.4pt, rounded corners=1.5pt, inner sep=3pt, align=center},
  lab/.style={font=\scriptsize, align=center, text=ink},
]

\def\dy{0.37}
\foreach \i in {1,...,8} {
  \pgfmathparse{(\i==4 || \i==8) ? 1 : 0}
  \ifnum\pgfmathresult=1
    \node[att] (a\i) at (0, \i*\dy) {attention};
  \else
    \node[gdn] (a\i) at (0, \i*\dy) {GDN};
  \fi
}
\node[lab] at (0, 4.22) {\textbf{3:1 hybrid}\\[-1pt]{\scriptsize\texttt{H3} (30.4M)}};
\node[lab, below=2pt of a1] {32.2~MiB};

\foreach \i in {1,...,8} {
  \pgfmathsetmacro\yy{\i*\dy + (\i>1 ? 0.30 : 0)}
  \ifnum\i=4
    \node[att] (b\i) at (2.30, \yy) {attention};
  \else
    \node[gdn] (b\i) at (2.30, \yy) {GDN};
  \fi
}
\node[ing] (bing) at (2.30, 1*\dy + 0.335) {\ingram{}};
\node[lab] at (2.30, 4.22) {\textbf{7:1 + single}\\[-1pt]{\scriptsize\texttt{L7\_wonly} (30.7M)}};
\node[lab, below=2pt of b1] {19.8~MiB};

\foreach \i in {1,...,8} {
  \pgfmathsetmacro\yy{\i*\dy + (\i>1 ? 0.30 : 0) + (\i>5 ? 0.30 : 0)}
  \ifnum\i=4
    \node[att] (c\i) at (4.60, \yy) {attention};
  \else
    \node[gdn] (c\i) at (4.60, \yy) {GDN};
  \fi
}
\node[ing] (cing1) at (4.60, 1*\dy + 0.335) {\ingram{}};
\node[ing] (cing2) at (4.60, 5*\dy + 0.30 + 0.335) {\ingram{}};
\node[lab] at (4.60, 4.22) {\textbf{7:1 + dual+c}\\[-1pt]{\scriptsize\texttt{L7\_dcw} (31.2M)}};
\node[lab, below=2pt of c1] {25.7~MiB};

\node[lab, text=mute] at (2.30, -0.58) {bf16 state per session at 16,384 tokens};
\node[lab] at (2.30, 4.85) {(a) Parameter-matched models compared};

\begin{scope}[xshift=7.55cm]
\node[tok, draw=none] (t0) at (0.0, 0) {$\cdots$};
\node[tok, fill=cat3!18] (t1) at (0.95, 0) {tmp};
\node[tok, fill=cat3!18] (t2) at (2.0, 0) {\_};
\node[tok] (t3) at (3.05, 0) {folder};
\node[tok, draw=none] (t4) at (4.0, 0) {$\cdots$};
\node[tok, fill=cat3!18] (t5) at (4.95, 0) {tmp};
\node[tok, fill=cat3!18] (t6) at (6.0, 0) {\_};
\node[tok, densely dashed] (t7) at (7.05, 0) {folder};

\foreach \j in {1,2,3,5,6} { \node[hid] (h\j) at (t\j |- 0, 0.85) {}; \draw[ink!45, line width=0.3pt] (t\j) -- (h\j); }
\node[lab, text=mute, anchor=east, align=right] at (0.58, 0.98) {hidden state\\[-1pt]after block 1 or 5};

\draw[decorate, decoration={brace, mirror, amplitude=3pt}, ink!70] (t1.south west) ++(0,-0.06) -- ($(t2.south east)+(0,-0.06)$)
  node[midway, below=4pt, lab] {cue $c$, $N = 2$};
\draw[decorate, decoration={brace, mirror, amplitude=3pt}, ink!70] (t5.south west) ++(0,-0.06) -- ($(t6.south east)+(0,-0.06)$)
  node[midway, below=4pt, lab] {same cue $c$};
\node[lab, below=7pt of t7] {predicted};

\node[box, fill=cat3!14, minimum width=2.7cm] (slot) at (3.05, 2.95)
  {dynamic slot $S_c$ of this session\\[-1pt]{\scriptsize address: 61-bit hash of $c$}};
\node[box, fill=ink!4, densely dashed, draw=mute, anchor=west] (table) at (6.45, 2.20)
  {optional static row $R_c$\\[-1pt]{\scriptsize $R{=}0$ by default}};

\draw[->, cat3!70!black, line width=0.75pt] (h3) -- (slot.south)
  node[pos=0.52, left=2pt, lab, text=cat3!50!black] {write\\$S_c \leftarrow S_c + \beta\,(v - S_c)$};
\draw[->, cat1!85!black, line width=0.75pt] (slot.east) -| (h6.north)
  node[pos=0.74, left=2pt, lab, text=cat1!70!black] {read $S_c$};
\draw[->, mute, line width=0.45pt, densely dashed] (table.west) -- (6.0, 2.20);
\node[lab, anchor=west] at (6.15, 1.35) {$x \leftarrow x + \alpha\, W_O\, m_t$};
\draw[->, ink!55, line width=0.45pt, densely dashed] (h6.east) to[out=0, in=90] (t7.north);

\node[lab, text=mute] at (4.45, -1.15) {token cues $N \in \{1, 2, 4, 8, 16, 32\}$ + canonical byte cues $c_8, c_{16}$};
\node[lab] at (4.45, 4.85) {(b) One write and one read of writes-only \ingram{}};
\end{scope}
\end{tikzpicture}}
\caption{(a) Parameter-matched 8-block models compared in our 1.31B-token suite: the 3:1 hybrid
\texttt{H3} (30.4M), the 7:1 hybrid with one \ingram{} placement and no static table
\texttt{L7\_wonly} (30.7M), and the 7:1 hybrid with dual placements, canonical byte cues, and no
static table \texttt{L7\_dcw} (31.2M), with bf16 session state at 16,384 tokens below each stack.
(b) One write and one read of writes-only \ingram{} ($R = 0$ by default) for one cue length
$N = 2$ on a held-out trajectory naming \texttt{tmp\_folder}; an optional static row $R_c$ is
shown dashed (Section~\ref{sec:method-rw}).}
\label{fig:overview}
\end{figure}
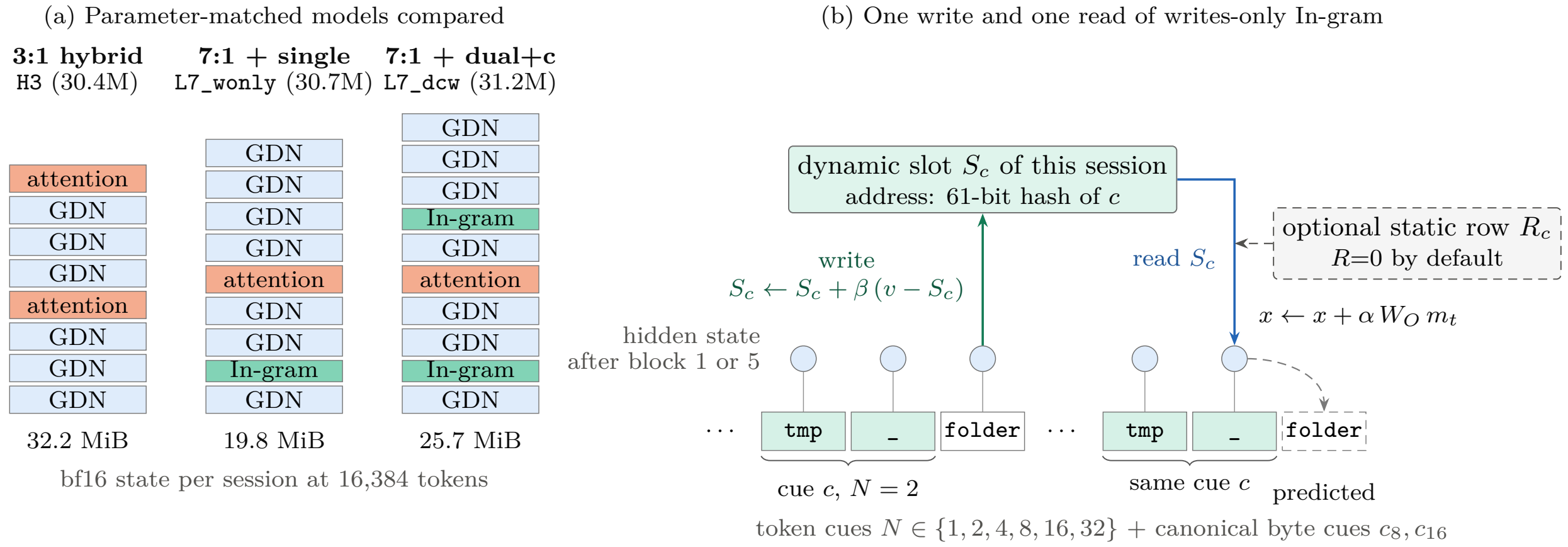

We introduce In-Context N-gram Memory (\ingram{}; Figure~\ref{fig:overview}), a hash-addressed
memory layer trained end to end inside a hybrid sequence model. At every position, for six token
cue lengths $N \in \{1, 2, 4, 8, 16, 32\}$ and two canonical JSON-unescaped byte cues
($c_8, c_{16}$) that align raw code files with JSON-escaped tool arguments, the layer writes a
learned note into a session slot addressed by the cue's 61-bit hash via a gated delta rule. When
the same cue ends at a later position, the layer reads that slot and adds a gated projection to the
hidden state. Because addresses depend solely on token ids, the write-and-read schedule is known
before the forward pass: training runs in parallel through a segmented prefix scan, and decoding
executes at $O(1)$ cost per token independent of context length. Unlike static hashed $N$-gram
tables, our default configuration uses no static table (\emph{writes-only} \ingram{}), which avoids
the multi-epoch overfitting observed in our 55.8M--64.8M controls and matches the parameter count
of a 3:1 hybrid without \ingram{}.

We evaluate \ingram{} on 16k-token SWE-rebench agent trajectories across four independent seeds
(Section~\ref{sec:setup}). At 1.31B training tokens, a pre-registered 30.7M-parameter 7:1 hybrid
with one \ingram{} placement (\texttt{L7\_wonly}) reaches 0.4335 nats per token against 0.4443 for
the parameter-matched 30.4M 3:1 hybrid (\texttt{H3}) and 0.4683 for the 7:1 hybrid without
\ingram{}, with 38.5\% less session state (Table~\ref{tab:v2-main}). Adding a second placement and
canonical JSON-unescaped byte cues (\texttt{L7\_dcw}, 31.2M parameters) lowers held-out loss to
0.4297 nats, improves every token subset including novel tokens (1.2606 vs.\ 1.2852) and older
rebindings (0.4701 vs.\ 0.4912), and raises 64k-token verbatim code copy from 49.2\% to 83.9\% and
64k multi-key retrieval from 15.3\% to 68.5\% (Figure~\ref{fig:v2-coding}). Under 94\% SnapKV
eviction on the remaining softmax-attention layer ($K = 256$), \texttt{L7\_dcw} loses 0.0087 nats
(against 0.1045 for \texttt{H3}) and achieves lower loss than the uncompressed 32.0~MiB \texttt{H3}
cache at 10.5~MiB of total state (Figure~\ref{fig:v2-snapkv}). In a symmetric roofline model
(Section~\ref{sec:serving}), halving softmax-attention layers with writes-only \ingram{} increases
the largest context that fits on a 128~GB laptop from 430k to 763k tokens.

\section{Method}
\label{sec:method}

\ingram{} is a dynamic memory layer inserted between two blocks of a sequence model, and each
insertion is a \emph{placement}. At every position the layer writes to and reads from a per-session
slot store addressed by deterministic hashes of the preceding context, the \emph{cue}; positions
interact only through this memory (Figure~\ref{fig:overview}b).

\subsection{Token cues, canonical byte cues, and slots}
\label{sec:method-cues}

Let $w_1, \dots, w_L$ be the token ids of a context, and let $x_t \in \mathbb{R}^d$ be the hidden
state at position $t$ where the layer is inserted. For a token cue length $N$, the cue at position
$t \ge N$ is the $N$-gram $c = (w_{t-N+1}, \dots, w_t)$ ending at $t$. A polynomial hash maps $c$
to a 61-bit address,
\begin{equation}
a_N(c) = \Bigl( \sum_{i=0}^{N-1} (w_{t-i} + 1)\, p_N^{\,i} \bmod (2^{61} - 1) \Bigr) \oplus s_N ,
\label{eq:hash}
\end{equation}
with a distinct prime $p_N$ and salt $s_N$ per cue stream. We use six token cue lengths,
$N \in \{1, 2, 4, 8, 16, 32\}$, each with its own memory.

Software-agent trajectories frequently read raw source code and later emit the same span inside a
JSON tool-call argument, where newlines become \texttt{\textbackslash n}, quotes become
\texttt{\textbackslash"}, and byte-pair tokenization shifts across escape boundaries. To bridge
this tokenization shift without changing the model's token vocabulary, we add two \emph{canonical
byte cues}, $c_8$ and $c_{16}$. As tokens arrive from $1$ to $t$, a strictly causal byte decoder
maps each token to its UTF-8 bytes, unescapes standard JSON string escapes (\texttt{\textbackslash n},
\texttt{\textbackslash t}, \texttt{\textbackslash r}, \texttt{\textbackslash"},
\texttt{\textbackslash\textbackslash}), and hashes the trailing 8 or 16 canonical bytes ending at
position $t$ with Equation~\ref{eq:hash}. Both raw code lines and their JSON-escaped tool-call
copies therefore hash to the same address once 8 or 16 canonical bytes match, while depending only
on tokens $w_1, \dots, w_t$.

Each cue addresses a per-session \emph{slot} $S_c \in \mathbb{R}^{d_m}$ ($d_m = 64$), initialized
to zero on first write and keyed by the full 61-bit address so distinct cues collide only on 61-bit
hash collisions. An optional static \emph{table row} $R_c \in \mathbb{R}^{d_m}$ drawn from a shared
$2^{16}$-row parameter table (as in Engram \citep{engram2026}) can be summed into each read.
Because our 1.31B-token factorial experiments establish that this static table overfits multi-epoch
training repositories while degrading held-out novel-token loss (Section~\ref{sec:v2-main}), our
default configuration sets the static table to zero ($R_c = 0$, \emph{writes-only} \ingram{}),
adding only $0.30$M--$0.80$M projection parameters to a 7:1 hybrid at width 256.

\subsection{Write, read, and bounded-LRU eviction}
\label{sec:method-rw}

At every position $p$ and for each cue stream, the layer writes to the slot of the cue $c$ that
ended at $p - 1$. The note $v_p$ and write strength $\beta_p$ are computed from $x_p$:
\begin{equation}
v_p = W_v x_p, \qquad \beta_p = \sigma(u^{\top} x_p + b), \qquad
S_c \leftarrow S_c + \beta_p\, (v_p - S_c) ,
\label{eq:write}
\end{equation}
where $W_v \in \mathbb{R}^{d_m \times d}$, $u \in \mathbb{R}^d$, and scalar $b$ are learned per cue
stream. Because $S_c$ starts at zero and updates via a convex combination with weight $\beta_p \in
(0, 1)$, each slot stores an exponentially weighted summary of the hidden states that followed
earlier occurrences of $c$, weighting more recent occurrences higher when write strengths are equal.

At position $t$ and for each cue stream $k \in \{1, \dots, K_{\mathrm{cue}}\}$, the layer reads the
slot $S_c$ (plus optional $R_c$) of the cue $c$ ending at $t$, using only writes from positions
$p < t$:
\begin{equation}
r^{(k)}_t = R_c + S_c .
\label{eq:read}
\end{equation}
If no earlier position wrote to $c$ (or $t$ precedes the cue's minimum length), $S_c = 0$ and an
empty-slot flag $e^{(k)}_t = 1$ is set. Concatenating $r^{(k)}_t$ and $e^{(k)}_t$ across all
$K_{\mathrm{cue}}$ streams gives $m_t \in \mathbb{R}^{K_{\mathrm{cue}}(d_m + 1)}$, which is added
to the residual stream through an RMS-normalized dot-product gate:
\begin{equation}
\alpha_t = \sigma\!\left( \frac{\langle \mathrm{norm}(x_t),\, \mathrm{norm}(W_K m_t) \rangle}{\sqrt{d}} \right),
\qquad x_t \leftarrow x_t + \alpha_t\, W_O m_t ,
\label{eq:gate}
\end{equation}
where $W_K, W_O \in \mathbb{R}^{d \times K_{\mathrm{cue}}(d_m + 1)}$ are learned projection
matrices and $\mathrm{norm}$ denotes RMS normalization with a learned gain. When $c$ ended at an
earlier position $t'$, its slot carries a note from $x_{t'+1}$ (the token that followed $c$), and
therefore position $t$ receives a representation of earlier continuations across all cue scales at
once.
Disabling writes ($S_c \equiv 0$, $R_c \neq 0$) reduces the layer to a static hashed $N$-gram
table, which is our parameter-matched control (\texttt{H3\_static}).

For strict $O(1)$ session memory independent of context length, the slot store also supports a
4-way set-associative least-recently-used (LRU) cache of capacity $M$ slots per cue stream: a cue
hashes to a set of four slots, and writing an uncached cue evicts the least recently accessed entry
in its set. Section~\ref{sec:v2-snapkv} evaluates bounded LRU across $M \in [256, 8192]$ alongside
SnapKV eviction on the remaining softmax-attention layer.

\subsection{Parallel training, streaming decoding, and placement}
\label{sec:method-train}

Because every cue address depends solely on token ids, the full schedule of writes, reads, and
bounded-LRU evictions is determined before the forward pass. For each batch we build this schedule
on the CPU by sorting writes by slot and position and linking each read to the latest write before
it. Since Equation~\ref{eq:write} is affine in $S_c$, $S \mapsto (1 - \beta) S + \beta v$, a
parallel Hillis--Steele segmented prefix scan \citep{hillis1986} computes every post-write slot
state across the sequence at depth $O(\log L_{\mathrm{slot}})$ and propagates exact gradients to
$W_v, u, b, W_K, W_O$.

During autoregressive decoding, each new token hashes one cue per stream, reads one slot, and
writes one slot at constant cost per token. Automated float64 unit tests in our repository verify zero autograd Jacobian leakage from future tokens (exact $0.0$) and future hidden states
($< 10^{-13}$), exact numerical equivalence ($< 10^{-12}$) between parallel scan training and
sequential streaming decoding for both unbounded and bounded-LRU stores, and JSON-escape invariance
and causality of the canonical byte cues.

In our 8-block models, a single placement is inserted after block 1 (\texttt{L7\_wonly}, six token
cues, 30.7M parameters). Our dual canonical configuration (\texttt{L7\_dcw}, 31.2M parameters) adds
a second placement after block 5 and includes $c_8, c_{16}$ ($K_{\mathrm{cue}} = 8$) so that an
early layer supplies surface continuations before the softmax-attention layer at block 4 and a late
layer retrieves contextualized representations after attention. Each placement maintains its own
write projections, gate, and dynamic slots.

\section{Experimental setup}
\label{sec:setup}

We train and evaluate on SWE-rebench agent trajectories recorded with OpenHands
\citep{swerebench,swerebenchtraj,openhands}. Each trajectory is rendered in message order:
assistant text, tool calls as JSON of name and arguments, and tool outputs verbatim, with the
shared system prompt omitted. We tokenize with the GPT-2 byte-pair vocabulary and use the first
16,384 trajectories. A SHA-256 hash of the repository name assigns entire repositories to training
or evaluation with zero repository overlap: 15,680 trajectories (1.65B tokens) form the training
set and 704 trajectories (69.8M tokens) are held out. Each training example is a contiguous window
of 16,384 tokens drawn from a trajectory sampled proportionally to length, with uniform start
offset.

Every model stacks 8 blocks of width $d = 256$ (4 heads of width 64, GELU MLP of hidden width 512,
pre-RMSNorm residuals, untied input embedding and output head). Each block's sequence mixer is
either Gated DeltaNet (GDN) \citep{yang2025gdn} via \texttt{flash-linear-attention} or standard
causal softmax attention with rotary position embeddings (RoPE \citep{su2024roformer}) and
query-key RMS normalization (QK-norm \citep{henry2020qknorm}), with no convolution or SiLU on
attention values (\texttt{attn\_conv=0}). A 3:1 hybrid (\texttt{H3}, 30.4M) places softmax
attention at blocks 4 and 8; a 7:1 hybrid (\texttt{H7}, 30.4M) places softmax attention at block 4
only. In our 164M-token development sweep (Appendix~\ref{app:wave-a}), we verify directly that
standard RoPE + QK-norm outperforms depthwise-convolved attention (\texttt{attn\_conv=4}, with
SiLU on attention values and no QK-norm) on both \texttt{H3}
(0.7258 vs.\ 0.7350 nats) and \texttt{L7} (0.5967 vs.\ 0.6089 nats).

All models train with AdamW ($\beta_1 = 0.9$, $\beta_2 = 0.999$, weight decay 0.1 on matrix
weights excluding embeddings and hashed tables, gradient clip 1.0, linear warmup of 200 steps,
cosine decay to 1\% of peak LR) in bfloat16 autocast with fp32 \ingram{} reads and writes on one
NVIDIA RTX~4090 per run. At batch size 1 and $L = 16{,}384$, 10,000 steps equal 164M tokens and
80,000 steps equal 1.31B tokens. Step $k$ of seed $s$ draws its window from
\texttt{np.random.SeedSequence([s, k])} so that every seed follows a statistically independent
training stream while pairing all arms identically at the same seed. Peak learning rates were
selected on development seeds 0 and 1 across $\{2 \times 10^{-3}, 4 \times 10^{-3}\}$ in the 31-run
development sweep (Table~\ref{tab:v2-wave-a}): $2 \times 10^{-3}$ achieved lower 16k validation
loss on all five arms and eliminated the $4 \times 10^{-3}$ outlier seeds, and was locked for all
1.31B-token runs.

Every 1.31B-token checkpoint runs five deterministic evaluations.
(1) \emph{16k SWE-rebench NLL} scores 32 fixed held-out windows (524,256 tokens,
\texttt{eval\_seed=987654}), decomposed into overall loss, far exact repeats (match length
$\ge 4$, distance $\ge 512$), near repeats (distance $< 512$), novel tokens (match length $< 4$),
older-value tokens (where the latest occurrence of the preceding bigram had a different next token
while an earlier occurrence matched the target), and \ingram{} ablation.
(2) \emph{Verbatim code-span copy} (\texttt{code\_edit\_copy}) at 16k, 32k, and 64k tokens (using
NTK RoPE scaling beyond 16k) buries 24 held-out code snippets past the initial 280 tokens and
queries them either verbatim (12 raw spans) or JSON-escaped inside a tool-call argument (12 JSON
spans).
(3) \emph{Multi-key code retrieval} (\texttt{code\_multikey}) at 16k, 32k, and 64k tokens buries
12 distinct Python constant bindings across real SWE-rebench distractors and queries one random
key.
(4) \emph{Older vs.\ latest rebinding} (\texttt{code\_rebind\_older}) at 16k tokens defines the
same symbol twice under distinct section headers (\texttt{\# release\_v1}, \texttt{\# release\_v2})
and queries both the latest and older section-qualified value.
(5) \emph{Memory-bounded inference curves} on the same 16-window 16k subset sweep bounded-LRU
capacity $M \in \{256, \dots, 8192\}$ on \ingram{} models and triangular-pooled SnapKV eviction
\citep{li2024snapkv} ($S = 256$ prefix sinks, $W = 512$ recent window, $K \in \{256, 512, 1024,
2048, 4096\}$ salient slots, kernel width 9) on the softmax-attention layers of every arm, alongside
16k/32k/64k prefill latency and peak VRAM. Reported session-state sizes exclude dynamic slot memory
when writes are disabled (\texttt{H3\_static}).

We committed the development selection rules, the 3-seed learned-address SimHash comparison
(seeds 10--12, $L = 4{,}096$, 5,000 steps), and the five-arm 1.31B-token confirmatory suite
(\texttt{H3}, \texttt{H7}, \texttt{H3\_static}, \texttt{L7\_wonly}, \texttt{L7\_dual\_canon};
seeds 30--33, disjoint from development seeds 0--1) to the repository before launching runs. After
the five-arm suite revealed that static hashed tables overfit multi-epoch training repositories on
both \texttt{H3\_static} and \texttt{L7\_dual\_canon}, we ran a 4-seed follow-up
(\texttt{L7\_dual\_canon\_wonly}, abbreviated \texttt{L7\_dcw}) on the same seeds 30--33 and
optimization recipe to test that diagnosis directly. All paired comparisons report mean $\pm$ SD across seeds, 10,000-resample 95\% percentile
bootstrap confidence intervals, two-sided paired $t$-test $p$-values, and Holm-adjusted $p$-values
within each test family (Table~\ref{tab:v2-tests}). All code, logs, checkpoints, and automated
causality tests are committed in the project repository.

\section{Results}
\label{sec:results}

\subsection{Repeats in agentic sessions}
\label{sec:repeats}

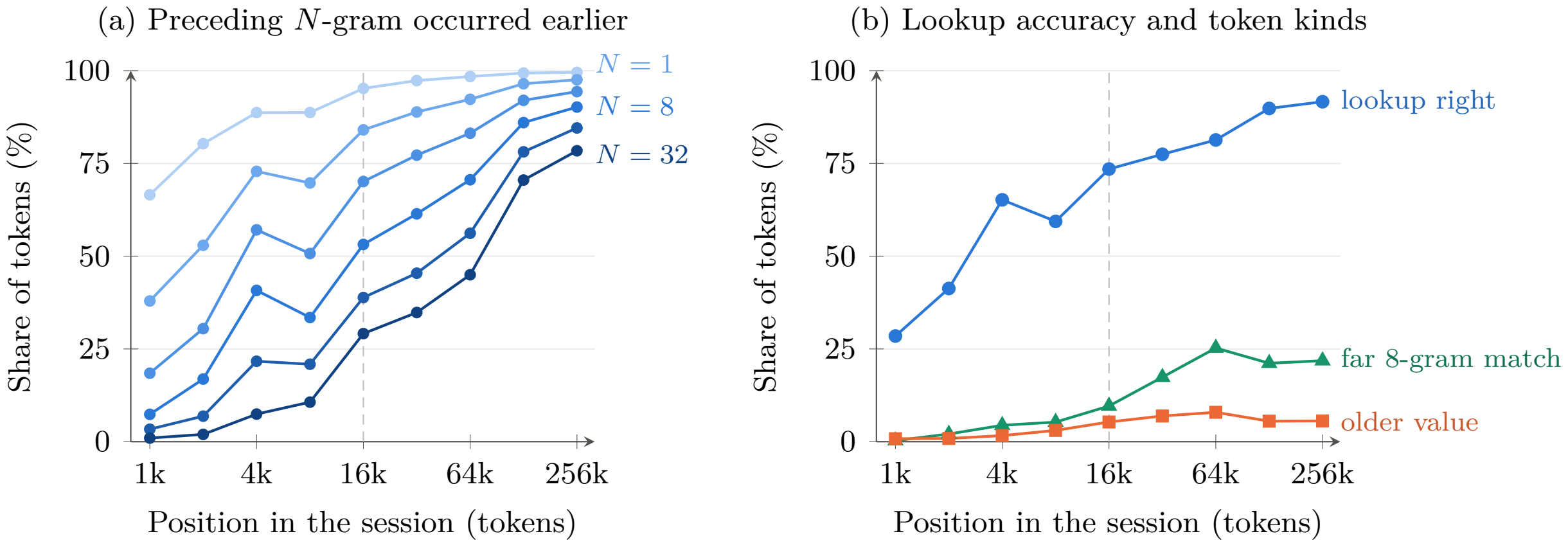
\begin{figure}[tb]
\centering
\begin{tikzpicture}
\begin{groupplot}[
  group style={group size=2 by 1, horizontal sep=2.9cm},
  height=5.4cm,
  axis lines=left, axis line style={mute}, tick style={mute},
  ymajorgrids, grid style={black!8},
  tick label style={font=\footnotesize}, label style={font=\footnotesize},
  title style={font=\footnotesize},
  xmode=log, xmin=0.8, xmax=330,
  xtick={1.024,4.096,16.384,65.536,262.144}, xticklabels={1k,4k,16k,64k,256k},
  xlabel={Position in the session (tokens)},
  ymin=0, ymax=100, ytick={0,25,50,75,100}, clip=false,
]
\nextgroupplot[title={(a) Preceding $N$-gram occurred earlier}, width=0.385\textwidth,
  ylabel={Share of tokens (\%)}]
\draw[black!25, densely dashed] (axis cs:16.384,0) -- (axis cs:16.384,100);
\addplot[ramp1!55, thick, mark=*, mark size=1.3pt] table[x=ktok, y=s1]{generated/gram_ctx.dat};
\addplot[ramp1, thick, mark=*, mark size=1.3pt] table[x=ktok, y=s2]{generated/gram_ctx.dat};
\addplot[ramp1!50!ramp2, thick, mark=*, mark size=1.3pt] table[x=ktok, y=s4]{generated/gram_ctx.dat};
\addplot[ramp2, thick, mark=*, mark size=1.3pt] table[x=ktok, y=s8]{generated/gram_ctx.dat};
\addplot[ramp2!50!ramp3, thick, mark=*, mark size=1.3pt] table[x=ktok, y=s16]{generated/gram_ctx.dat};
\addplot[ramp3, thick, mark=*, mark size=1.3pt] table[x=ktok, y=s32]{generated/gram_ctx.dat};
\node[font=\scriptsize, anchor=west, text=ramp1!80!ramp2] at (axis cs:280,102) {$N=1$};
\node[font=\scriptsize, anchor=west, text=ramp2] at (axis cs:280,90.5) {$N=8$};
\node[font=\scriptsize, anchor=west, text=ramp3] at (axis cs:280,77.5) {$N=32$};

\nextgroupplot[title={(b) Lookup accuracy and token kinds}, width=0.385\textwidth,
  ylabel={Share of tokens (\%)}]
\draw[black!25, densely dashed] (axis cs:16.384,0) -- (axis cs:16.384,100);
\addplot[cat1, thick, mark=*, mark size=1.6pt] table[x=ktok, y=lookup]{generated/gram_ctx.dat};
\addplot[cat3!85!black, thick, mark=triangle*, mark size=2pt] table[x=ktok, y=far]{generated/gram_ctx.dat};
\addplot[cat2, thick, mark=square*, mark size=1.5pt] table[x=ktok, y=older]{generated/gram_ctx.dat};
\node[font=\scriptsize, anchor=west, text=cat1!85!black] at (axis cs:280,91.6) {lookup right};
\node[font=\scriptsize, anchor=west, text=cat3!65!black] at (axis cs:280,22) {far 8-gram match};
\node[font=\scriptsize, anchor=west, text=cat2!85!black] at (axis cs:280,5.6) {older value};
\end{groupplot}
\end{tikzpicture}
\caption{Repeat statistics of the 704 held-out SWE-rebench trajectories, read from their first
token, by position in the session. (a) Share of tokens whose preceding $N$-gram occurred earlier in
the session, for the six token cue lengths of \ingram{}. (b) Share of tokens predicted by the
longest-match lookup of Section~\ref{sec:repeats}, share whose preceding 8-gram occurred more than
512 tokens earlier, and share for which an older continuation of a 4-token cue is right while the
most recent one is wrong. Points pool position ranges (up to 1k, 1k to 2k, and so on); 566
trajectories reach 64k tokens and 134 reach 128k. The dashed line marks 16,384 tokens, the training
context of our models.}
\label{fig:repeats}
\end{figure}

In the 32 evaluation windows of 16,384 tokens, the $N$-gram preceding a token has already occurred
in the same window for 94.6\% of tokens at $N = 1$, 77.0\% at $N = 4$, and 65.5\% at $N = 8$. A
parameter-free lookup that copies the continuation of the longest earlier match ($N = 8$ down to
$1$) predicts 78.8\% of next tokens. Because held-out trajectories have a median length of 96k
tokens, repeats grow denser with session depth (Figure~\ref{fig:repeats}): the preceding 8-gram
occurred earlier for 53.2\% of tokens at positions 8k to 16k and for 90.2\% beyond 128k, and
longest-match accuracy rises from 73.5\% to 91.6\%. Our 16,384-token training windows therefore contain
fewer verbatim repeats than full agent sessions.

\subsection{Confirmatory 1.31B-token suite and static-table overfitting}
\label{sec:v2-main}

\begin{table}[tb]
\centering
\scriptsize
\setlength{\tabcolsep}{2.4pt}
\begin{tabular}{@{}lrrrrrrrrrr@{}}
\toprule
Model & Params & State & 16k All & Far-Rep & Novel & OldVal & \texttt{ec16} (JSON) & \texttt{ec64} & \texttt{mk16} / \texttt{mk64} & \texttt{reb\_old} \\
& & (MiB) & (nats) & (nats) & (nats) & (nats) & (\%) & (\%) & (\%) & (\%) \\
\midrule
\texttt{H3} (3:1) & 30.4M & 32.2 & 0.4443$\pm$0.0026 & 0.2441 & 1.2852 & 0.4912 & 53.0 (46.3) & 49.2 & 44.7 / 15.3 & 10.5 \\
\texttt{H7} (7:1) & 30.4M & 16.2 & 0.4683$\pm$0.0104 & 0.3135 & 1.3046 & 0.5968 & 50.9 (45.2) & 49.6 & 22.8 / 9.2 & 3.9 \\
\texttt{H3\_static} & 55.8M & 32.2 & 0.4573$\pm$0.0045 & 0.2703 & 1.3053 & 0.5329 & 51.9 (46.9) & 49.2 & 33.6 / 16.1 & 7.6 \\
\texttt{L7\_wonly} & 30.7M & 19.8 & 0.4335$\pm$0.0012 & 0.2164 & 1.2640 & 0.4993 & 77.3 (65.2) & 80.5 & 59.0 / 50.1 & 81.1 \\
\texttt{L7\_dual\_canon} & 64.8M & 25.7 & 0.4445$\pm$0.0038 & 0.2125 & 1.3047 & 0.4978 & 81.2 (71.4) & 82.6 & 74.7 / \textbf{69.3} & \textbf{86.0} \\
\texttt{L7\_dcw} & 31.2M & 25.7 & \textbf{0.4297}$\pm$0.0004 & \textbf{0.2054} & \textbf{1.2606} & \textbf{0.4701} & \textbf{81.2} (\textbf{72.0}) & \textbf{83.9} & \textbf{74.7} / 68.5 & 84.6 \\
\bottomrule
\end{tabular}

\caption{1.31B-token suite ($80{,}000$ steps, $L = 16{,}384$, standard RoPE + QK-norm attention,
$n = 4$ independent \texttt{SeedSequence} seeds 30--33, $\mathrm{lr} = 2 \times 10^{-3}$). State
is bf16 session memory at 16,384 tokens (excluding the static table). 16k NLL is evaluated on 32
fixed held-out windows (524,256 tokens); \texttt{ec16}/\texttt{ec64} are verbatim code-span copy
accuracies (with JSON-escaped accuracy in parentheses), \texttt{mk16}/\texttt{mk64} are 12-binding
multi-key accuracies, and \texttt{reb\_old} is section-qualified older-rebinding accuracy. Paired
tests and Holm-adjusted $p$-values are in Table~\ref{tab:v2-tests}; per-seed losses are in
Table~\ref{tab:v2-seeds}.}
\label{tab:v2-main}
\end{table}

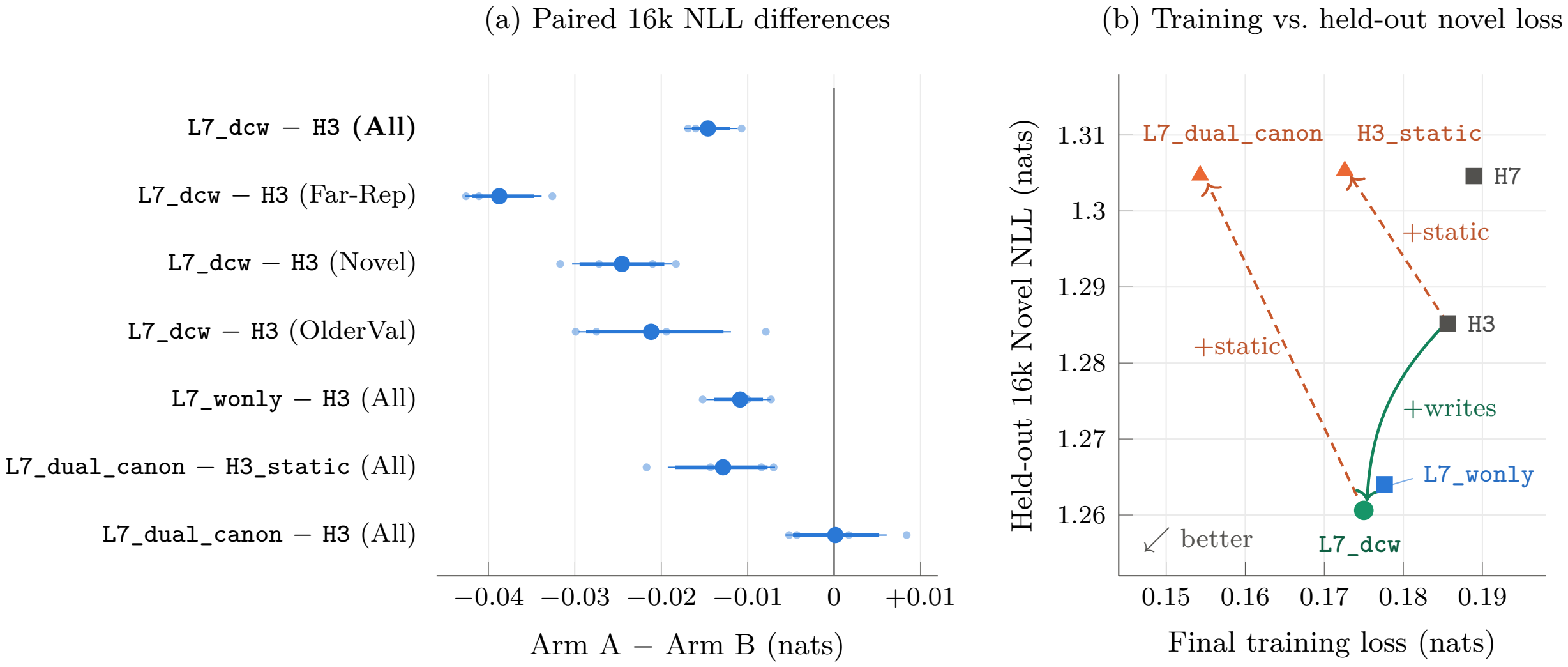
\begin{figure}[tb]
\centering
\resizebox{\textwidth}{!}{\begin{tikzpicture}
\begin{axis}[
  name=leftpanel,
  scale only axis, width=5.4cm, height=5.4cm, clip=false,
  xmin=-0.046, xmax=0.012, ymin=0.4, ymax=7.8,
  axis x line*=bottom, axis y line*=left, axis line style={mute}, tick style={mute},
  y axis line style={draw=none}, ytick style={draw=none},
  xmajorgrids, grid style={black!8},
  xtick={-0.04,-0.03,-0.02,-0.01,0,0.01},
  xticklabels={$-0.04$,$-0.03$,$-0.02$,$-0.01$,$0$,$+0.01$},
  scaled x ticks=false,
  tick label style={font=\scriptsize}, label style={font=\footnotesize},
  xlabel={Arm A $-$ Arm B (nats)},
  ytick={1,2,3,4,5,6,7},
  yticklabels={
    {\texttt{L7\_dual\_canon} $-$ \texttt{H3} (All)},
    {\texttt{L7\_dual\_canon} $-$ \texttt{H3\_static} (All)},
    {\texttt{L7\_wonly} $-$ \texttt{H3} (All)},
    {\texttt{L7\_dcw} $-$ \texttt{H3} (OlderVal)},
    {\texttt{L7\_dcw} $-$ \texttt{H3} (Novel)},
    {\texttt{L7\_dcw} $-$ \texttt{H3} (Far-Rep)},
    {\textbf{\texttt{L7\_dcw} $-$ \texttt{H3} (All)}}
  },
  yticklabel style={font=\scriptsize, anchor=east, xshift=-2pt},
  title={(a) Paired 16k NLL differences},
  title style={font=\footnotesize, yshift=2pt},
]
\draw[ink!60, line width=0.5pt] (axis cs:0,0.4) -- (axis cs:0,7.6);
\addplot[only marks, mark=*, mark size=1.0pt, cat1, opacity=0.45]
  table[x=d, y=y]{generated/v2_forest_seeds.dat};
\addplot[only marks, mark=*, mark size=2.3pt, cat1,
  error bars/.cd, x dir=both, x explicit, error bar style={line width=1.1pt, cat1}, error mark options={draw=none}]
  table[x=d, y=y, x error minus expr=\thisrow{d}-\thisrow{lo}, x error plus expr=\thisrow{hi}-\thisrow{d}]{generated/v2_forest.dat};
\end{axis}

\begin{axis}[
  at={(leftpanel.east)}, anchor=west, xshift=1.95cm,
  scale only axis, width=4.6cm, height=5.4cm, clip=false,
  xmin=0.144, xmax=0.198, ymin=1.252, ymax=1.318,
  axis x line*=bottom, axis y line*=left, axis line style={mute}, tick style={mute},
  xmajorgrids, ymajorgrids, grid style={black!8},
  xtick={0.15,0.16,0.17,0.18,0.19},
  ytick={1.26,1.27,1.28,1.29,1.30,1.31},
  tick label style={font=\scriptsize}, label style={font=\footnotesize},
  xlabel={Final training loss (nats)},
  ylabel={Held-out 16k Novel NLL (nats)},
  ylabel style={yshift=-2pt},
  title={(b) Training vs.\ held-out novel loss},
  title style={font=\footnotesize, yshift=2pt},
]
\draw[->, cat2!85!black, line width=0.8pt, densely dashed]
  (axis cs:0.1856,1.2852) -- (axis cs:0.1733,1.3046)
  node[pos=0.52, above right, font=\scriptsize, text=cat2!80!black, inner sep=1pt] {$+$static};
\draw[->, cat2!85!black, line width=0.8pt, densely dashed]
  (axis cs:0.1750,1.2606) -- (axis cs:0.1552,1.3037)
  node[pos=0.50, left, font=\scriptsize, text=cat2!80!black, inner sep=1pt] {$+$static};
\draw[->, cat3!75!black, line width=0.9pt]
  (axis cs:0.1848,1.2846) to[bend right=20]
  node[pos=0.40, below right, font=\scriptsize, text=cat3!60!black, inner sep=2pt] {$+$writes}
  (axis cs:0.1754,1.2618);

\node[font=\scriptsize, text=mute, anchor=south west] at (axis cs:0.1455,1.2535) {$\swarrow$ better};

\addplot[only marks, mark=square*, mark size=2.3pt, mute] coordinates {(0.1856,1.2852) (0.1889,1.3046)};
\addplot[only marks, mark=triangle*, mark size=2.8pt, cat2] coordinates {(0.1726,1.3053) (0.1543,1.3047)};
\addplot[only marks, mark=square*, mark size=2.4pt, cat1] coordinates {(0.1776,1.2640)};
\addplot[only marks, mark=*, mark size=2.8pt, cat3!85!black] coordinates {(0.1750,1.2606)};

\node[font=\scriptsize, text=ink!75, anchor=west] at (axis cs:0.1866,1.2852) {\texttt{H3}};
\node[font=\scriptsize, text=ink!75, anchor=west] at (axis cs:0.1899,1.3046) {\texttt{H7}};
\node[font=\scriptsize, text=cat2!80!black, anchor=south west] at (axis cs:0.1726,1.3072) {\texttt{H3\_static}};
\node[font=\scriptsize, text=cat2!80!black, anchor=south west] at (axis cs:0.1455,1.3072) {\texttt{L7\_dual\_canon}};
\draw[cat1!60, line width=0.4pt] (axis cs:0.1786,1.2640) -- (axis cs:0.1812,1.2648);
\node[font=\scriptsize, text=cat1!90!black, anchor=west] at (axis cs:0.1810,1.2650) {\texttt{L7\_wonly}};
\node[font=\scriptsize, anchor=north, text=cat3!55!black] at (axis cs:0.1745,1.2588) {\textbf{\texttt{L7\_dcw}}};
\end{axis}
\end{tikzpicture}}
\caption{(a) Paired 16k NLL differences across the four independent \texttt{SeedSequence} seeds
30--33 at 1.31B training tokens (Table~\ref{tab:v2-tests}): large circles are means with 95\%
bootstrap intervals (10,000 resamples) and small dots are single seeds. Left of zero favours Arm~A.
(b) Final training loss against held-out 16k novel-token NLL across all six arms. Dashed arrows
show the effect of adding a 25.5M--33.6M static hashed table (\texttt{H3} $\to$ \texttt{H3\_static}
and \texttt{L7\_dcw} $\to$ \texttt{L7\_dual\_canon}): training loss falls while held-out novel NLL
increases. The solid arrow shows dynamic writes alone (\texttt{H3} $\to$ \texttt{L7\_dcw}), which
lower both.}
\label{fig:v2-main}
\end{figure}

Table~\ref{tab:v2-main} and Figure~\ref{fig:v2-main} present the 1.31B-token results across all
six arms on four independent \texttt{SeedSequence} seeds (30--33), with full paired statistics and
Holm-adjusted $p$-values in Table~\ref{tab:v2-tests}. Among the five pre-registered arms,
removing one softmax-attention layer without \ingram{} degrades 16k loss from 0.4443 (\texttt{H3})
to 0.4683 (\texttt{H7}). Adding a single writes-only \ingram{} placement with zero static table
(\texttt{L7\_wonly}, 30.7M parameters) reverses that deficit and beats parameter-matched
\texttt{H3} (30.4M) on all four seeds: 0.4335 $\pm$ 0.0012 against 0.4443 $\pm$ 0.0026
($\Delta = -0.0109 \pm 0.0033$, 95\% CI $[-0.0139, -0.0082]$, $p = 0.0070$, $p_{\mathrm{Holm}} =
0.0210$; Test~T3). \texttt{L7\_wonly} reduces far-repeat loss by 0.0277 nats ($p = 0.0008$) and
novel-token loss by 0.0212 nats ($p = 0.0224$), while using 38.5\% less bf16 session state (19.8
vs.\ 32.2~MiB) and prefilling 64k contexts faster than \texttt{H3} (62 vs.\ 66~ms;
Table~\ref{tab:v2-prefill}).

Comparing the static-table arms exposes a sharp multi-epoch overfitting effect at 1.31B tokens
(Figure~\ref{fig:v2-main}b). Adding a 25.5M-parameter static table with writes disabled
(\texttt{H3\_static}, 55.8M) lowers training loss from 0.1856 to 0.1726 while raising held-out
16k loss from 0.4443 to 0.4573 and novel-token loss from 1.2852 to 1.3053 ($+0.0201$ nats). The development-selected \texttt{L7\_dual\_canon} (64.8M, retaining a 33.6M static table alongside dual
dynamic placements and canonical byte cues) beats parameter-matched \texttt{H3\_static} across
every metric ($\Delta = -0.0129$ nats, $p = 0.0312$; Test~T2), yet matches \texttt{H3} on overall
16k NLL (0.4445 vs.\ 0.4443, $p = 0.9650$; Test~T1) because its lowest training loss (0.1543)
incurs the same $+0.0196$-nat novel-token penalty (1.3047 vs.\ 1.2852), offsetting its
$-0.0316$-nat far-repeat gain ($p = 0.0027$).

Testing that diagnosis directly in our 4-seed follow-up on the same seeds 30--33, removing the
33.6M static table from \texttt{L7\_dual\_canon} produces \texttt{L7\_dcw} (31.2M parameters,
$R = 0$). Dropping the static table cuts held-out 16k loss by 0.0147 nats ($p = 0.0040$) and
novel-token loss by 0.0441 nats ($p = 0.0007$) at half the parameters. Against parameter-matched
\texttt{H3} (30.4M), \texttt{L7\_dcw} achieves 0.4297 $\pm$ 0.0004 against 0.4443 $\pm$ 0.0026
($\Delta = -0.0146 \pm 0.0027$, 95\% CI $[-0.0164, -0.0120]$, $p = 0.0018$, $p_{\mathrm{Holm}} =
0.0088$; every seed of \texttt{L7\_dcw} lies between 0.4293 and 0.4301) and beats \texttt{H3} in
all four token buckets simultaneously: far repeats ($-0.0387$, $p = 0.0004$), near repeats
(0.1724 vs.\ 0.1737), novel tokens ($-0.0245$, $p = 0.0039$), and older rebindings ($-0.0212$,
$p = 0.0236$). Relative to single-layer \texttt{L7\_wonly}, dual placement and canonical byte cues
lower overall 16k loss by 0.0037 nats ($p = 0.0164$) and older-value loss by 0.0292 nats
($p = 0.0008$).

\subsection{Real coding retrieval and 64k extrapolation}
\label{sec:v2-coding}

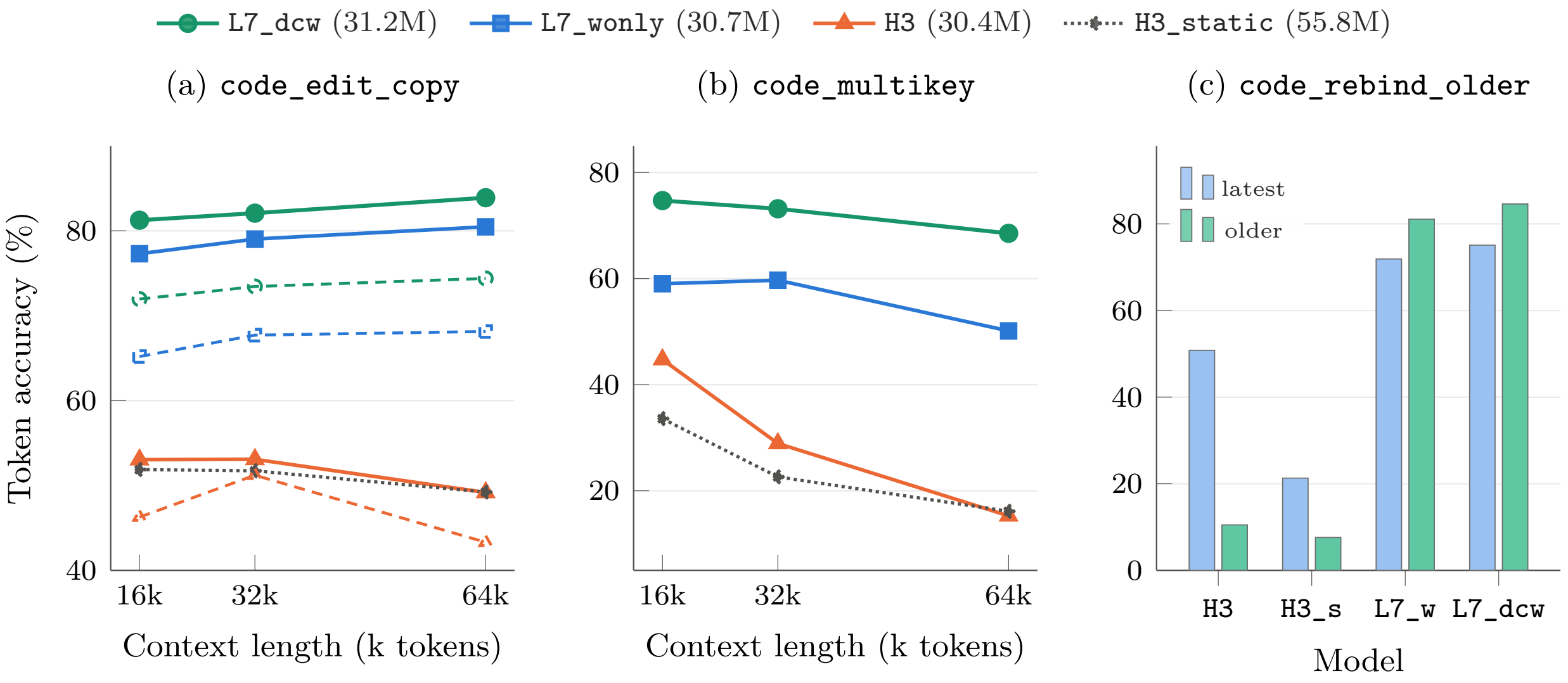
\begin{figure}[tb]
\centering
\resizebox{\textwidth}{!}{\begin{tikzpicture}
\begin{groupplot}[
  group style={group size=3 by 1, horizontal sep=1.15cm},
  scale only axis, width=3.9cm, height=4.1cm,
  axis x line*=bottom, axis y line*=left, axis line style={mute}, tick style={mute},
  ymajorgrids, grid style={black!8},
  tick label style={font=\scriptsize}, label style={font=\footnotesize},
  title style={font=\footnotesize, yshift=2pt},
]

\nextgroupplot[
  title={(a) \texttt{code\_edit\_copy}},
  xlabel={Context length (k tokens)},
  ylabel={Token accuracy (\%)},
  xmin=12, xmax=68, ymin=40, ymax=90,
  xtick={16,32,64}, xticklabels={16k,32k,64k},
  legend style={font=\scriptsize, draw=none, fill=white, fill opacity=0.85,
                at={(1.65,1.22)}, anchor=south, legend columns=4,
                /tikz/every even column/.append style={column sep=6pt}},
  legend cell align=left,
]
\addplot[cat3!85!black, line width=1.1pt, mark=*, mark size=2.1pt]
  table[x=L, y=l7dcw_ec]{generated/v2_coding_len.dat};
\addlegendentry{\texttt{L7\_dcw} (31.2M)}
\addplot[cat1, line width=1.0pt, mark=square*, mark size=1.9pt]
  table[x=L, y=l7w_ec]{generated/v2_coding_len.dat};
\addlegendentry{\texttt{L7\_wonly} (30.7M)}
\addplot[cat2, line width=1.0pt, mark=triangle*, mark size=2.2pt]
  table[x=L, y=h3_ec]{generated/v2_coding_len.dat};
\addlegendentry{\texttt{H3} (30.4M)}
\addplot[mute, line width=0.9pt, densely dotted, mark=diamond*, mark size=1.9pt]
  table[x=L, y=h3s_ec]{generated/v2_coding_len.dat};
\addlegendentry{\texttt{H3\_static} (55.8M)}
\addplot[cat3!85!black, line width=0.8pt, densely dashed, mark=o, mark size=1.8pt, forget plot]
  table[x=L, y=l7dcw_ecj]{generated/v2_coding_len.dat};
\addplot[cat1, line width=0.8pt, densely dashed, mark=square, mark size=1.6pt, forget plot]
  table[x=L, y=l7w_ecj]{generated/v2_coding_len.dat};
\addplot[cat2, line width=0.8pt, densely dashed, mark=triangle, mark size=1.8pt, forget plot]
  table[x=L, y=h3_ecj]{generated/v2_coding_len.dat};

\nextgroupplot[
  title={(b) \texttt{code\_multikey}},
  xlabel={Context length (k tokens)},
  xmin=12, xmax=68, ymin=5, ymax=85,
  xtick={16,32,64}, xticklabels={16k,32k,64k},
]
\addplot[cat3!85!black, line width=1.1pt, mark=*, mark size=2.1pt]
  table[x=L, y=l7dcw_mk]{generated/v2_coding_len.dat};
\addplot[cat1, line width=1.0pt, mark=square*, mark size=1.9pt]
  table[x=L, y=l7w_mk]{generated/v2_coding_len.dat};
\addplot[cat2, line width=1.0pt, mark=triangle*, mark size=2.2pt]
  table[x=L, y=h3_mk]{generated/v2_coding_len.dat};
\addplot[mute, line width=0.9pt, densely dotted, mark=diamond*, mark size=1.9pt]
  table[x=L, y=h3s_mk]{generated/v2_coding_len.dat};

\nextgroupplot[
  title={(c) \texttt{code\_rebind\_older}},
  ybar=2pt, bar width=7pt,
  ymin=0, ymax=98,
  enlarge x limits=0.22,
  symbolic x coords={H3,H3s,L7w,L7dcw},
  xticklabels={\texttt{H3},\texttt{H3\_s},\texttt{L7\_w},\texttt{L7\_dcw}},
  xtick=data,
  xlabel={Model},
  legend style={font=\tiny, draw=none, fill=white, fill opacity=0.85, at={(0.03,0.97)}, anchor=north west},
]
\addplot[fill=ramp1!70, draw=ink!60, line width=0.3pt] coordinates {(H3,50.8) (H3s,21.3) (L7w,71.9) (L7dcw,75.1)};
\addlegendentry{latest}
\addplot[fill=cat3!70, draw=ink!60, line width=0.3pt] coordinates {(H3,10.5) (H3s,7.6) (L7w,81.1) (L7dcw,84.6)};
\addlegendentry{older}
\end{groupplot}
\end{tikzpicture}}
\caption{Real coding retrieval and length extrapolation across four independent seeds at 1.31B
training tokens (Table~\ref{tab:v2-main}). (a) \texttt{code\_edit\_copy} token accuracy from 16k
to 64k context (4$\times$ training length under NTK RoPE scaling); solid lines combine raw and
JSON-escaped spans, dashed lines isolate JSON-escaped tool-call spans. (b) \texttt{code\_multikey}
accuracy across 12 buried Python bindings from 16k to 64k context. (c) \texttt{code\_rebind\_older}
accuracy at 16k context for latest versus section-qualified older bindings.}
\label{fig:v2-coding}
\end{figure}

Figure~\ref{fig:v2-coding} evaluates verbatim code-span copying, multi-key retrieval, and
section-qualified rebinding up to 64k tokens (4$\times$ the 16k training context). On
\texttt{code\_edit\_copy} at 16k, \texttt{H3} reaches 53.0\% token accuracy (59.8\% raw, 46.3\%
JSON-escaped), whereas \texttt{L7\_wonly} reaches 77.3\% ($+24.3$pp, $p = 0.0003$) and
\texttt{L7\_dcw} reaches 81.2\% ($+28.2$pp, $p < 0.0001$). Adding canonical byte cues $c_8, c_{16}$
with dual placement lifts JSON-escaped tool-call accuracy from 65.2\% (\texttt{L7\_wonly}) to
72.0\% (\texttt{L7\_dcw}, $+6.8$pp, $p = 0.0049$). Extending context to 64k with NTK RoPE scaling
degrades \texttt{H3} to 49.2\% (43.3\% JSON), whereas with length-invariant hash addressing
\texttt{L7\_wonly} maintains 80.5\% and \texttt{L7\_dcw} reaches 83.9\% (74.4\% JSON; $+34.7$pp
vs.\ \texttt{H3}, $p < 0.0001$).

On \texttt{code\_multikey} (12 buried bindings), \texttt{H3} falls from 44.7\% at 16k to 28.9\% at
32k and 15.3\% at 64k, and \texttt{H7} falls from 22.8\% to 9.2\%. \texttt{L7\_wonly} sustains
59.0\% at 16k and 50.1\% at 64k, while \texttt{L7\_dcw} reaches 74.7\% at 16k ($+30.0$pp vs.\
\texttt{H3}, $p = 0.0122$) and 68.5\% at 64k ($+53.2$pp vs.\ \texttt{H3}, $p = 0.0002$). Full
multi-token string exact match on \texttt{code\_multikey} remains low across all 30M--65M models
(0.00 to 0.10) because dropping the first token of a multi-token identifier after the key breaks
exact match. On \texttt{code\_rebind\_older} at 16k, where a section header disambiguates an
earlier assignment from a later overwrite, \texttt{H3} scores 50.8\% on latest bindings and 10.5\%
(0.00 exact match) on older bindings; \texttt{L7\_wonly} reaches 71.9\% / 81.1\% (0.40 exact), and
\texttt{L7\_dcw} reaches 75.1\% / 84.6\% (0.50 exact match, $+74.1$pp vs.\ \texttt{H3},
$p = 0.0026$).

\subsection{Bounded-LRU memory and SnapKV complementarity}
\label{sec:v2-snapkv}

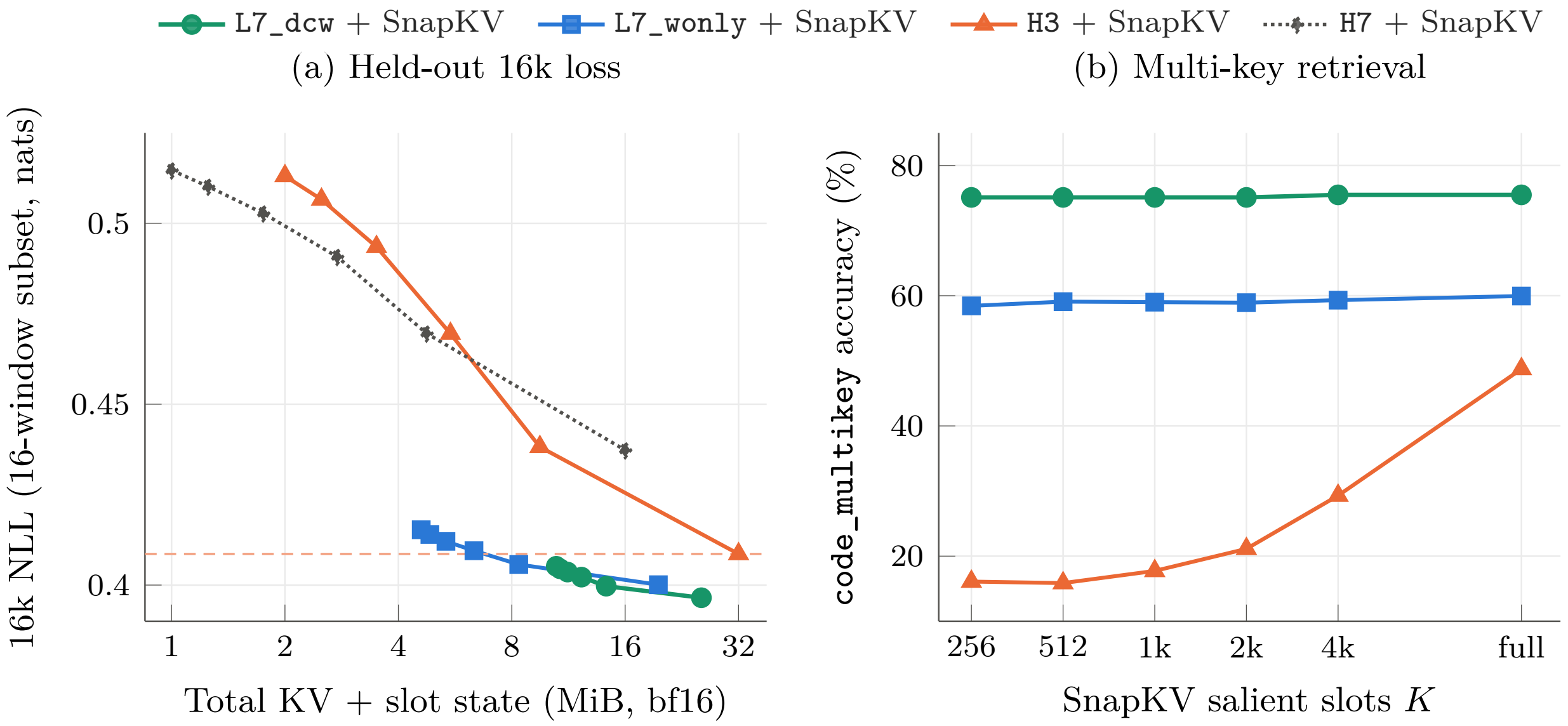
\begin{figure}[tb]
\centering
\resizebox{\textwidth}{!}{\begin{tikzpicture}
\begin{groupplot}[
  group style={group size=2 by 1, horizontal sep=1.55cm},
  scale only axis, width=5.6cm, height=4.4cm,
  axis x line*=bottom, axis y line*=left, axis line style={mute}, tick style={mute},
  xmajorgrids, ymajorgrids, grid style={black!8},
  tick label style={font=\scriptsize}, label style={font=\footnotesize},
  title style={font=\footnotesize, yshift=2pt},
]

\nextgroupplot[
  xmode=log, log basis x=2,
  title={(a) Held-out 16k loss},
  xlabel={Total KV + slot state (MiB, bf16)},
  ylabel={16k NLL (16-window subset, nats)},
  xmin=0.85, xmax=38, ymin=0.390, ymax=0.525,
  xtick={1,2,4,8,16,32}, xticklabels={1,2,4,8,16,32},
  legend style={font=\scriptsize, draw=none, fill=white, fill opacity=0.85,
                at={(1.14,1.16)}, anchor=south, legend columns=4,
                /tikz/every even column/.append style={column sep=6pt}},
  legend cell align=left,
]
\addplot[cat3!85!black, line width=1.1pt, mark=*, mark size=2.1pt]
  table[x=l7dcw_mb, y=l7dcw_nll]{generated/v2_snapkv.dat};
\addlegendentry{\texttt{L7\_dcw} + SnapKV}
\addplot[cat1, line width=1.0pt, mark=square*, mark size=1.9pt]
  table[x=l7w_mb, y=l7w_nll]{generated/v2_snapkv.dat};
\addlegendentry{\texttt{L7\_wonly} + SnapKV}
\addplot[cat2, line width=1.0pt, mark=triangle*, mark size=2.2pt]
  table[x=h3_mb, y=h3_nll]{generated/v2_snapkv.dat};
\addlegendentry{\texttt{H3} + SnapKV}
\addplot[mute, line width=0.9pt, densely dotted, mark=diamond*, mark size=1.8pt]
  table[x=h7_mb, y=h7_nll]{generated/v2_snapkv.dat};
\addlegendentry{\texttt{H7} + SnapKV}
\draw[cat2!60, densely dashed, line width=0.6pt] (axis cs:0.85,0.4086) -- (axis cs:38,0.4086);

\nextgroupplot[
  xmode=log, log basis x=2,
  title={(b) Multi-key retrieval},
  xlabel={SnapKV salient slots $K$},
  ylabel={\texttt{code\_multikey} accuracy (\%)},
  xmin=200, xmax=22000, ymin=10, ymax=85,
  xtick={256,512,1024,2048,4096,16384},
  xticklabels={256,512,1k,2k,4k,full},
]
\addplot[cat3!85!black, line width=1.1pt, mark=*, mark size=2.1pt]
  table[x=K, y=l7dcw_mk]{generated/v2_snapkv.dat};
\addplot[cat1, line width=1.0pt, mark=square*, mark size=1.9pt]
  table[x=K, y=l7w_mk]{generated/v2_snapkv.dat};
\addplot[cat2, line width=1.0pt, mark=triangle*, mark size=2.2pt]
  table[x=K, y=h3_mk]{generated/v2_snapkv.dat};
\end{groupplot}
\end{tikzpicture}}
\caption{Memory-bounded inference at 16k context on the shared 16-window subset ($n = 4$ seeds,
bf16 memory; Table~\ref{tab:v2-lru-snap}). (a) 16k NLL against total softmax-attention KV plus
\ingram{} slot memory under SnapKV eviction ($K \in \{256, 512, 1024, 2048, 4096, \text{full}\}$,
$S = 256$, $W = 512$). The dashed horizontal line marks uncompressed \texttt{H3} full KV (32.0~MiB,
0.4086 nats). (b) \texttt{code\_multikey} accuracy across the same SnapKV budgets.}
\label{fig:v2-snapkv}
\end{figure}

Figure~\ref{fig:v2-snapkv} and Table~\ref{tab:v2-lru-snap} evaluate strict $O(1)$ memory via
bounded-LRU eviction on \ingram{} slots and SnapKV eviction on the remaining softmax-attention
layers across the same 16-window 16k subset. Under bounded LRU with full softmax-attention KV,
capping \texttt{L7\_dcw} at $M = 4{,}096$ slots per stream (24.1~MiB total KV plus slots) yields
0.4021 nats, within 0.0056 nats of unbounded slots (0.3965) and below uncompressed \texttt{H3} full
KV (0.4086 at 32.0~MiB). Capping \texttt{L7\_wonly} at $M = 4{,}096$ (19.1~MiB) yields 0.4058 nats.

Applying SnapKV to the softmax-attention layers exposes a strong complementarity between \ingram{}
and KV eviction. On \texttt{H3}, evicting softmax-attention KV from full (32.0~MiB) to $K = 4{,}096$
(9.5~MiB) and $K = 256$ (2.0~MiB) raises 16k NLL from 0.4086 to 0.4382 and 0.5131 ($+0.1045$ nats)
and collapses \texttt{code\_multikey} accuracy from 48.8\% to 29.3\% and 16.1\%. When \ingram{}
handles verbatim lookup, evicting 94\% of the single remaining softmax-attention layer's KV cache
($K = 256$, 1.0~MiB KV) degrades \texttt{L7\_dcw} by only $+0.0087$ nats (0.3965 to 0.4052, at
10.5~MiB total KV plus slots). That configuration beats uncompressed 32.0~MiB \texttt{H3} full KV
(0.4086) at 3.0$\times$ less memory, and beats 9.5~MiB \texttt{H3} SnapKV $K = 4{,}096$ by
$-0.0329$ nats ($p = 0.0006$) and $+45.8$pp on \texttt{mk16} (75.1\% vs.\ 29.3\%, $p = 0.0008$).
Single-layer \texttt{L7\_wonly} at SnapKV $K = 256$ (4.6~MiB total) loses $+0.0152$ nats (0.4153)
and beats 9.5~MiB \texttt{H3} SnapKV $K = 4{,}096$ by $-0.0229$ nats ($p = 0.0012$) and $+29.1$pp
on \texttt{mk16} (58.4\% vs.\ 29.3\%, $p = 0.0026$) at less than half the memory.

\subsection{Comparison with learned discrete hash addressing}
\label{sec:v2-simhash}

\begin{table}[tb]
\centering
\scriptsize
\setlength{\tabcolsep}{3.0pt}
\begin{tabular}{@{}lrrrrrrrr@{}}
\toprule
Model ($8{\times}256$, $L{=}4{,}096$, $n{=}3$) & Params & 4k NLL & 16k NLL & Far-Rep & Novel & \texttt{ec16} & \texttt{mk16} & \texttt{reb\_old} \\
& & (nats) & (nats) & (nats) & (nats) & (\%) & (\%) & (\%) \\
\midrule
7:1 GDN + 12-bit SimHash (b1) & 30.7M & 1.0116$\pm$0.0203 & 0.9882$\pm$0.0233 & 1.0621 & 2.1905 & 57.6 & 30.2 & 32.2 \\
7:1 GDN + surface (b1) + SimHash (b5) & 56.1M & 0.7940$\pm$0.0025 & 0.7188$\pm$0.0048 & 0.4741 & 1.9132 & 76.8 & 54.1 & 57.8 \\
7:1 GDN + dual surface (b1, b5) & 56.2M & \textbf{0.7703}$\pm$0.0055 & \textbf{0.6933}$\pm$0.0061 & \textbf{0.4376} & \textbf{1.8675} & \textbf{77.5} & \textbf{57.7} & \textbf{58.3} \\
\bottomrule
\end{tabular}

\caption{Confirmatory comparison against learned 12-bit SimHash addressing on the 8$\times$256 7:1
GDN architecture ($L = 4{,}096$, 5,000 steps, batch 2, 41.0M tokens/run, three fresh seeds 10--12,
evaluated under exact discrete $O(1)$ hash lookup). Dual surface \ingram{} beats both
learned-address arms across every metric.}
\label{tab:v2-simhash}
\end{table}

To test whether learned discrete hash keys outperform fixed surface cues on real coding
trajectories, we pre-registered a 3-seed confirmatory comparison (seeds 10--12, $L = 4{,}096$,
5,000 steps, batch 2) on the same 8$\times$256 7:1 GDN backbone (Table~\ref{tab:v2-simhash}).
\texttt{SimHashOverlay} projects layer-normalized read and write states into $H = 4$ learned
12-bit binary codes ($d_m = 64$) via straight-through binarization \citep{charikar2002simhash}
with bit-balance and decorrelation regularization and two-stage hardening; at evaluation, codes
pack into 64-bit integer keys for exact discrete $O(1)$ lookup (verified to $< 10^{-12}$ against
sequential streaming). Pure 12-bit SimHash (30.7M parameters) transfers to open-vocabulary code
(16k NLL 0.9882 against 1.4993 when ablated), yet matched dual-surface \ingram{} (56.2M) beats
hybrid surface-plus-SimHash (56.1M) by $-0.0237 \pm 0.0048$ nats at 4k ($p = 0.0136$) and
$-0.0255 \pm 0.0042$ nats at 16k (0.6933 vs.\ 0.7188, $p = 0.0089$), and beats pure SimHash by
$-0.2949$ nats ($p = 0.0033$), while achieving the highest \texttt{ec16} (77.5\%), \texttt{mk16}
(57.7\%), and \texttt{rebind\_older} (58.3\%). Appendix~\ref{app:v1-archive} reports additional
scaling checks (up to 115.3M parameters), placement-grid runs, quantization checks, and
decode-latency benchmarks.

\section{Serving implications}
\label{sec:serving}

\ingram{} changes both the size of per-session serving state and where that state can reside. We
first report measured slot growth on held-out trajectories and then present three scenarios from a
symmetric roofline model. The scenarios assume a larger hybrid retains its quality with half or a
quarter of its softmax-attention layers plus writes-only \ingram{}; Section~\ref{sec:results}
supplies the empirical evidence up to 31.2M parameters (and 115.3M in Appendix~\ref{app:v1-archive}).

\subsection{State per session}
\label{sec:serving-kind}

\begin{figure}[tb]
\centering
\begin{tikzpicture}
\begin{groupplot}[
  group style={group size=2 by 1, horizontal sep=2.0cm},
  height=5.6cm,
  axis lines=left, axis line style={mute}, tick style={mute},
  ymajorgrids, grid style={black!8},
  tick label style={font=\footnotesize}, label style={font=\footnotesize},
  title style={font=\footnotesize},
  xmode=log, xmin=0.8, xmax=165,
  xtick={1.024,4.096,16.384,65.536,131.072}, xticklabels={1k,4k,16k,64k,128k},
  xlabel={Context length (tokens)},
]
\nextgroupplot[title={(a) Slots written per token of context}, width=0.36\textwidth,
  xtick={1.024,4.096,16.384,131.072}, xticklabels={1k,4k,16k,128k},
  ymin=0, ymax=6, ytick={0,2,4,6}, ylabel={Slots per token}]
\addplot[cat3!85!black, thick, mark=*, mark size=1.8pt] table[x=ktok, y=rate]{generated/state.dat};

\nextgroupplot[title={(b) State per session}, width=0.48\textwidth, clip=false,
  ymode=log, ymin=0.8, ymax=1500, ytick={1,10,100,1000}, yticklabels={1,10,100,1000},
  ylabel={State (MB)}]
\draw[black!25, densely dashed] (axis cs:16.384,0.8) -- (axis cs:16.384,1500);
\addplot[cat2, thick, mark=square*, mark size=1.8pt] table[x=ktok, y=h3]{generated/state.dat};
\addplot[cat3, thick, mark=triangle*, mark size=2.2pt] table[x=ktok, y=l7]{generated/state.dat};
\addplot[cat1, thick, mark=*, mark size=1.8pt] table[x=ktok, y=wp]{generated/state.dat};
\node[font=\footnotesize, anchor=west, text=cat2!85!black] at (axis cs:145,537) {3:1 hybrid};
\node[font=\footnotesize, anchor=west, text=cat3!70!black] at (axis cs:145,290) {7:1 + \ingram{}};
\node[font=\footnotesize, anchor=west, text=cat1!85!black] at (axis cs:145,45.5) {GDN + \ingram{}};
\end{groupplot}
\end{tikzpicture}
\caption{(a) Slots written by \ingram{} per token of context on held-out trajectories read from
their first token (six token cues): 704 trajectories up to 16,384 tokens, 566 at 65,536, and 134
at 131,072 (upper bound six). (b) Session state in fp32 computed from these slot counts for 8-block
width-256 models: at 131,072 tokens, 537~MB for the 3:1 hybrid, 314~MB for the 7:1 hybrid with one
\ingram{} placement, and 46~MB for GDN with \ingram{}. The dashed line marks 16,384 tokens, the
training context of our models.}
\label{fig:state}
\end{figure}
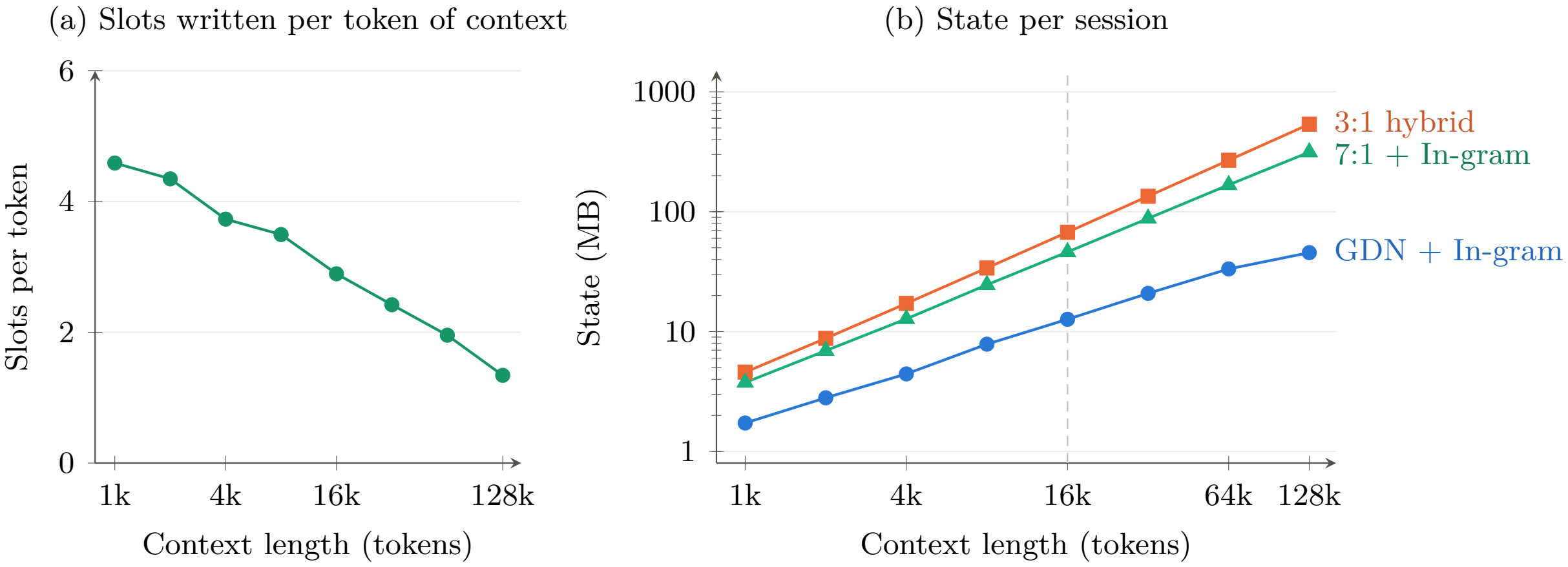

In our writes-only design ($R = 0$), \ingram{} adds no static parameter table and requires only
a per-session slot store holding one vector per written cue. Each generated token reads and writes
one slot per cue stream at $O(1)$ bandwidth independent of context length; the slot store can
therefore reside in ordinary host RAM or storage while softmax-attention caches require
high-bandwidth accelerator memory. Because the schedule depends solely on token ids, prefill populates all slots
in one pass.

Although an unbounded slot store grows when a session encounters new cues, its measured growth
rate declines with depth on held-out SWE-rebench trajectories (Figure~\ref{fig:state}a). For six
token cues, a session writes 2.89 slots per token after 16,384 tokens, 1.96 after 65,536 tokens,
and 1.34 after 131,072 tokens (adding 0.67 slots per token between 64k and 128k). After 131,072
tokens, the store holds 1.34 vectors of width 64 per token against a key and a value of width 256
in one softmax-attention layer, a factor of 6.0 smaller (2.8 times smaller at 16,384 tokens). On
the 16k evaluation windows (Table~\ref{tab:v2-main}), bf16 session state is 32.2~MiB for
\texttt{H3}, 19.8~MiB for \texttt{L7\_wonly} (38.5\% smaller), and 25.7~MiB for \texttt{L7\_dcw}
(20.2\% smaller). At 16k tokens, combining \ingram{} with SnapKV $K = 256$ on the single remaining
softmax-attention layer reduces total KV plus slot memory to 4.6~MiB (\texttt{L7\_wonly}) or
10.5~MiB (\texttt{L7\_dcw}); at 10.5~MiB, \texttt{L7\_dcw} achieves lower loss and higher retrieval
accuracy than uncompressed 32.0~MiB \texttt{H3} full KV, while 4.6~MiB \texttt{L7\_wonly} beats
9.5~MiB \texttt{H3} SnapKV $K = 4{,}096$ (Section~\ref{sec:v2-snapkv}).
Slot vectors also quantize to 4 bits at a measured cost of at most 0.0005 nats
(Appendix~\ref{app:other}).

\subsection{Roofline scenarios: laptop coding agents and shared replicas}
\label{sec:serving-local}

\begin{table}[tb]
\centering
\footnotesize
\setlength{\tabcolsep}{4pt}
{\small (a) Laptop-sized 36B hybrid (4.5 bits/param, 20.3~GB weights): largest context that fits}\\[3pt]
\begin{tabular}{@{}lccc@{}}
\toprule
& 10 softmax-attn & 5 softmax-attn & 3 softmax-attn \\
Machine & (3:1 hybrid) & + \ingram{} & + \ingram{} \\
\midrule
24 GB GPU + 32 GB RAM & 41k & 82k & 136k \\
Laptop, 32 GB unified memory & 90k & 173k & 281k \\
Laptop, 48 GB unified memory & 383k & 737k & 1.20M \\
\bottomrule
\end{tabular}
\\[8pt]
{\small (b) 128~GB workstation (Qwen3.8-Flash-Next-shaped): largest context that fits}\\[3pt]
\begin{tabular}{@{}lccc@{}}
\toprule
& 12 softmax-attn & 6 softmax-attn & 4 softmax-attn \\
Machine & (as released) & + \ingram{} & + \ingram{} \\
\midrule
RTX 4090, 24 GB + 128 GB RAM & 669k & 1.34M & 2.01M \\
Laptop, 128 GB unified memory & 430k & 763k & 1.08M \\
Mini PC, 128 GB unified memory & 627k & 1.11M & 1.58M \\
\bottomrule
\end{tabular}
\\[8pt]
{\small (c) Shared replica (Kimi~K3.1~Pro-shaped): state per session and sessions per replica}\\[3pt]
\begin{tabular}{@{}lcccccc@{}}
\toprule
& \multicolumn{3}{c}{128k-token sessions} & \multicolumn{3}{c}{1M-token sessions} \\
\cmidrule(lr){2-4}\cmidrule(lr){5-7}
& GPU state & host state & sessions & GPU state & host state & sessions \\
Configuration & (GB) & (GB) & per replica & (GB) & (GB) & per replica \\
\midrule
24 softmax-attn layers (as released) & 4.5 & 0.0 & 558 & 32.7 & 0.0 & 76 \\
12 softmax-attn layers + \ingram{} & 2.5 & 0.4 & 988 & 16.7 & 3.3 & 149 \\
6 softmax-attn layers + \ingram{} & 1.6 & 0.4 & 1,605 & 8.6 & 3.3 & 289 \\
\bottomrule
\end{tabular}

\caption{Three scenarios from a symmetric roofline model with writes-only \ingram{} (zero static
table) and fixed linear-layer state deducted in all scenarios. (a) A 36B-parameter 3:1 hybrid in the $<$40B laptop envelope \citep{yen2026laptop}
(40 layers, 10 dense GQA softmax-attention layers with 8 KV heads of width 128 in fp16, 4.5
bits/param weights, \ingram{} slot width 256 in fp16, 1.5 slots/token, 24 bytes of index per slot):
usable memory is 22~GB VRAM + 24~GB host RAM on the 24~GB GPU workstation, 24~GB on the 32~GB
laptop, and 36~GB on the 48~GB laptop. (b) A model shaped like Qwen3.8-Flash-Next (48 layers, 12
sparse-attention as released): weights and existing $N$-gram tables at 4.5 bits/param, attention
cache in fp16, \ingram{} slot width 512 in fp16, 1.5 slots/token, 24 bytes of index per slot.
Usable memory is 110~GB on the 128~GB laptop (546~GB/s) and 115~GB on the mini PC (273~GB/s); the
first machine stores non-expert weights, GDN state, and attention cache in 22~GB VRAM and experts
plus slots in 120~GB host RAM. (c) A model shaped like Kimi~K3.1~Pro (69 linear, 24
sparse-attention as released) on 32 accelerators with 141~GB HBM each (90\% usable), 1,561~GB
weights, fp16 attention cache, removed softmax-attention layers replaced by linear layers, and
\ingram{} slot width 1,024 in fp16 (1.5 slots/token, 24-byte index) stored in host RAM.}
\label{tab:serving}
\end{table}

Recent benchmarks show that open models small enough for a 48~GB laptop ($<$40B parameters at
4-bit precision) trail top closed models by 5 to 7 months on agentic coding and STEM reasoning
\citep{yen2026laptop}; consumer laptops and single 24~GB GPUs are therefore a primary deployment
target for local coding agents. On these machines, weights consume most of memory and
KV capacity limits usable session length (Table~\ref{tab:serving}a). For a 36B-parameter 3:1
hybrid (20.3~GB weights, 41.0~KB/token of fp16 KV across 10 softmax-attention layers), halving
softmax-attention layers to five cuts KV state to 20.5~KB/token while writes-only \ingram{} adds
0.8~KB/token (and 0.00~GB of static weights). On a 24~GB GPU, maximum context in VRAM rises from
41k to 82k tokens with five softmax-attention layers (and 136k with three) when \ingram{} slots
reside in host RAM. On a 32~GB laptop (24~GB usable), maximum context increases from 90k to 173k
and 281k tokens; on a 48~GB laptop (36~GB usable), it increases from 383k to 737k and 1.20M tokens
(662k and 1.01M at the worst-case bound of 6 slots/token).

The same accounting holds for larger local workstations (Table~\ref{tab:serving}b). As released,
the 12 softmax-attention layers of a Qwen3.8-Flash-Next-shaped model require 25.3~KB of cache and
index per token. Halving softmax-attention layers to six cuts that to 12.7~KB per token while
writes-only \ingram{} adds 1.6~KB per token and 0.00~GB of static table weights. On a 128~GB
unified-memory laptop (110~GB usable), maximum context rises from 430k tokens to 763k with six
softmax-attention layers and to 1.08M with four (573k and 737k at the worst-case bound of 6
slots/token). Decode throughput stays at 142 to 146 tokens per second at 256k context because
sparse attention reads a bounded top-$K$ set per step.

On a shared 32-accelerator datacenter replica shaped like Kimi~K3.1~Pro
(Table~\ref{tab:serving}c), one 1M-token session occupies 32.7~GB on accelerators (32.3~GB of it
attention cache and index). Replacing half of the softmax-attention layers with linear layers and
writes-only \ingram{} cuts accelerator state to 16.7~GB plus 3.3~GB of slots in host RAM and raises
concurrent sessions per replica from 76 to 149 (and to 289 at a quarter of softmax-attention
layers). Because reading weights dominates decode step time (12.3 to 13.8~ms across all three
configurations), replica throughput scales linearly with concurrent sessions.

\section{Related work}
\label{sec:related}

Hybrid language models interleave softmax attention with linear-attention or state-space layers
\citep{mistral5,qwen38fn,kimilinear,nemotron35}, trading attention cache size against long-context
retrieval. In an ablation of the GLM-5 report, adapting a 9B full-attention model to a 1:1 Gated
DeltaNet hybrid reduced 64k RULER accuracy from 85.35 to 76.76 \citep{glm5}. Orthogonal to layer
ratio, inference-time KV eviction methods such as SnapKV \citep{li2024snapkv} pool attention
salience scores to retain a bounded set of prefix sinks, recent tokens, and salient middle tokens,
while MATCH \citep{ma2026match} unmasks retrieved chunks inside sliding-window attention. Our
results in Section~\ref{sec:v2-snapkv} show that \ingram{} and SnapKV compose directly: offloading
verbatim copy to \ingram{} makes the remaining softmax-attention layer 7$\times$ to 12$\times$
less sensitive to SnapKV eviction.

Static hashed $N$-gram tables such as Engram \citep{engram2026} and the 51B-parameter $N$-gram
embeddings of Qwen3.8-Flash-Next \citep{qwen38fn} store parametric corpus knowledge in fixed
weights with no in-context writes; on our repo-disjoint 1.31B-token runs, those static tables
overfit training repositories whereas writes-only \ingram{} improves both repeats and novel tokens. Delta
N-gram \citep{wu2026deltangram} writes a sparse inference-time patch onto a frozen model's static
table across requests, whereas \ingram{} starts each session empty and trains end to end with the
backbone. $N$-gram heads \citep{akyurek2024} retrieve earlier continuations of exact $N$-grams
inside the model through an attention mask with uniform averaging; \ingram{} replaces that mask
with $O(1)$ hashed slots, a learned write strength, a gate, and canonical JSON-unescaped byte
cues. Induction heads in Transformers likewise implement smoothed in-context $N$-gram estimators
\citep{dangelo2026}. Output-level cache language models \citep{kuhn1990,grave2017}, pointer
mixtures \citep{merity2017}, and Copy-Paste language models \citep{godey2026} adjust the final
token distribution directly; \ingram{} writes into internal hidden states so later attention and
GDN blocks compose retrieved notes before prediction.

Several methods extend recurrent models with learned sparse addressing. Sparse Delta Memory
\citep{cabannes2026} replaces Gated DeltaNet's dense outer product with product-key sparse reads
and writes, RAM-Net \citep{xiao2026} addresses a fixed slot array through a learned decoder, and
Latest Exact Match Attention \citep{broesamle2026} binarizes queries and keys to attend to the
latest exact match in $O(1)$ time, analogous to learned SimHash \citep{charikar2002simhash}. HOLA
\citep{cui2026} retains high-residual exact key-value pairs alongside a delta-rule state, Resona
\citep{wang2025resona} retrieves context chunks with learned encoders, Titans \citep{behrouz2025}
update a neural memory at test time, and product-key memory layers \citep{lample2019,berges2025}
are static parametric tables. Unlike learned-address memories, \ingram{} derives addresses
deterministically from token ids and canonical bytes before the forward pass, enabling parallel
prefix-scan training and exact recall from the first training step. On real 8$\times$256 GDN coding
trajectories (Section~\ref{sec:v2-simhash}), exact surface \ingram{} outperforms learned 12-bit
SimHash on every metric, while learned sparse memories remain complementary for non-verbatim
approximate matches.

\section{Discussion}
\label{sec:discussion}

Softmax attention and \ingram{} perform the same residual operation, adding a vector retrieved from
earlier positions to the hidden state, and differ in the key used for retrieval. Softmax attention
computes learned queries and keys from hidden states and stores a key-value pair for every token,
whereas \ingram{} hashes token $N$-grams and canonical JSON-unescaped bytes determined before the
forward pass and stores one vector per distinct cue. Separating those two roles explains both main
findings of this work. First, freeing a 7:1 hybrid's single softmax-attention layer and seven GDN
blocks from verbatim copying allows a 31.2M-parameter writes-only model (\texttt{L7\_dcw}) to beat
the parameter-matched 30.4M 3:1 hybrid (\texttt{H3}) on far exact repeats ($-0.0387$ nats), 64k
code retrieval ($+34.7$pp on \texttt{code\_edit\_copy}, $+53.2$pp on \texttt{code\_multikey}),
novel tokens ($-0.0245$ nats), and older rebindings ($-0.0212$ nats; Table~\ref{tab:v2-main}). Second, once verbatim recall moves to \ingram{},
evicting 94\% of the remaining softmax-attention KV cache under SnapKV ($K = 256$, 1.0~MiB KV)
loses only 0.0087 nats and 0.4 percentage points on \texttt{code\_multikey}, against $+0.1045$
nats and $-32.7$ percentage points on \texttt{H3} (Figure~\ref{fig:v2-snapkv}).

Our 1.31B-token factorial runs show why static hashed $N$-gram tables and dynamic session slots
fill distinct roles and are best decoupled. Static tables such as Engram \citep{engram2026} and the
51B-parameter $N$-gram embeddings of Qwen3.8-Flash-Next \citep{qwen38fn} are parametric corpus
memories designed to offload factual and library knowledge from a small or sparse backbone trained
on broad, diverse corpora: in Epoch AI's evaluations, laptop-sized open models ($<$40B parameters)
lag top closed models by over 28 months on offline factual recall while trailing by 5 to 7 months
on agentic coding \citep{yen2026laptop}. On our repo-disjoint 1.31B-token SWE-rebench benchmark, however, adding
a 25.5M--33.6M static table ($2^{16}$ rows per cue) lowers training loss while raising held-out
novel-token loss by 0.020 to 0.044 nats on both \texttt{H3\_static} and \texttt{L7\_dual\_canon}
(Figure~\ref{fig:v2-main}b) because training-repository identifiers do not recur in held-out
repositories. Writes-only dynamic slots ($R = 0$) avoid that repository memorization and generalize
across held-out repositories with $+0.80$M projection parameters over \texttt{H7} ($+0.87$M over
\texttt{H3}) for dual canonical placements. Conversely, our learned-address comparison confirms
that exact surface cues outperform learned 12-bit SimHash addressing on verbatim-dense coding
trajectories (0.6933 vs.\ 0.7188 nats at 16k; Table~\ref{tab:v2-simhash}).

Three directions follow from these 31M-parameter, 1.31B-token measurements: first, scaling
writes-only dual canonical \ingram{} to 1B--10B pretraining runs on multi-domain corpora will test
how dynamic session slots pair with a separate static $N$-gram table when broad single-epoch
pretraining supplies transferable parametric knowledge, and whether full-string exact match on
\texttt{code\_multikey} rises alongside model capacity. Second, because \ingram{} reduces SnapKV sensitivity by 7$\times$ to 12$\times$ at 16k tokens,
from-scratch pretraining of sparser hybrids (7:1 or 15:1) paired with aggressive KV eviction is a
direct target for bounding attention state at 256k-token contexts. Third, fusing CPU/GPU asynchronous hash lookup with paged KV
serving engines will measure end-to-end multi-tenant throughput with \ingram{} slots resident in
host memory.

\bibliographystyle{plainnat}
\bibliography{references}

\clearpage
\appendix
\section{Paired statistical tests, per-seed tables, and development ablations}
\label{app:v2-extra}

\subsection{Paired statistical tests and per-seed 16k losses}
\label{app:v2-tests}

\begin{table}[!htb]
\centering
\scriptsize
\setlength{\tabcolsep}{2.6pt}
\begin{tabular}{@{}lrrrrr@{}}
\toprule
Comparison ($n{=}4$, seeds 30--33) & Arm A & Arm B & Paired $\Delta \pm$ SD & 95\% Bootstrap CI & $p$ / $p_{\mathrm{Holm}}$ \\
\midrule
\multicolumn{6}{@{}l}{\textit{Pre-registered NLL tests (T1--T3)}} \\
T1: \texttt{L7\_dual\_canon} $-$ \texttt{H3} (16k All) & 0.4445 & 0.4443 & $+0.0001\pm0.0063$ & $[-0.0048,\,+0.0052]$ & 0.9650 / 0.9650 \\
T2: \texttt{L7\_dual\_canon} $-$ \texttt{H3\_static} (16k All) & 0.4445 & 0.4573 & $-0.0129\pm0.0067$ & $[-0.0184,\,-0.0077]$ & 0.0312 / 0.0623 \\
T3: \texttt{L7\_wonly} $-$ \texttt{H3} (16k All) & 0.4335 & 0.4443 & $-0.0109\pm0.0033$ & $[-0.0139,\,-0.0082]$ & 0.0070 / 0.0210 \\
\midrule
\multicolumn{6}{@{}l}{\textit{Follow-up writes-only dual+canon (\texttt{L7\_dcw})}} \\
\texttt{L7\_dcw} $-$ \texttt{H3} (16k All) & 0.4297 & 0.4443 & $-0.0146\pm0.0027$ & $[-0.0164,\,-0.0120]$ & 0.0018 / 0.0088 \\
\texttt{L7\_dcw} $-$ \texttt{H3} (16k Far-Rep) & 0.2054 & 0.2441 & $-0.0387\pm0.0044$ & $[-0.0418,\,-0.0347]$ & 0.0004 / 0.0024 \\
\texttt{L7\_dcw} $-$ \texttt{H3} (16k Novel) & 1.2606 & 1.2852 & $-0.0245\pm0.0061$ & $[-0.0294,\,-0.0196]$ & 0.0039 / 0.0156 \\
\texttt{L7\_dcw} $-$ \texttt{H3} (16k OldVal) & 0.4701 & 0.4912 & $-0.0212\pm0.0099$ & $[-0.0287,\,-0.0128]$ & 0.0236 / 0.0329 \\
\texttt{L7\_dcw} $-$ \texttt{L7\_wonly} (16k All) & 0.4297 & 0.4335 & $-0.0037\pm0.0015$ & $[-0.0049,\,-0.0025]$ & 0.0164 / 0.0329 \\
\texttt{L7\_dcw} $-$ \texttt{L7\_dual\_canon} (16k All) & 0.4297 & 0.4445 & $-0.0147\pm0.0037$ & $[-0.0178,\,-0.0117]$ & 0.0040 / 0.0156 \\
\midrule
\multicolumn{6}{@{}l}{\textit{Real coding retrieval (\texttt{L7\_dcw} $-$ \texttt{H3})}} \\
\texttt{ec16} all (\%) & 81.2 & 53.0 & $+28.2\pm1.6$ & $[+26.7,\,+29.3]$ & $<0.0001$ / 0.0002 \\
\texttt{ec16} JSON-escaped (\%) & 72.0 & 46.3 & $+25.7\pm2.6$ & $[+23.2,\,+27.3]$ & 0.0003 / 0.0008 \\
\texttt{ec64} all (\%) & 83.9 & 49.2 & $+34.7\pm1.6$ & $[+33.5,\,+36.3]$ & $<0.0001$ / 0.0002 \\
\texttt{mk16} (\%) & 74.7 & 44.7 & $+30.0\pm11.0$ & $[+19.3,\,+36.6]$ & 0.0122 / 0.0122 \\
\texttt{mk64} (\%) & 68.5 & 15.3 & $+53.2\pm4.4$ & $[+50.4,\,+57.6]$ & 0.0002 / 0.0006 \\
\texttt{rebind\_older} (\%) & 84.6 & 10.5 & $+74.1\pm15.8$ & $[+58.2,\,+84.9]$ & 0.0026 / 0.0051 \\
\midrule
\multicolumn{6}{@{}l}{\textit{SnapKV complementarity (T4)}} \\
\texttt{L7\_dcw}[K256] $-$ \texttt{H3}[K4096] (NLL) & 0.4052 & 0.4382 & $-0.0329\pm0.0043$ & $[-0.0362,\,-0.0292]$ & 0.0006 / 0.0025 \\
\texttt{L7\_dcw}[K256] $-$ \texttt{H3}[K256] (NLL) & 0.4052 & 0.5131 & $-0.1078\pm0.0041$ & $[-0.1112,\,-0.1045]$ & $<0.0001$ / $<0.0001$ \\
\texttt{L7\_dcw}[K256] $-$ \texttt{H3}[K4096] (\texttt{mk16} \%) & 75.1 & 29.3 & $+45.8\pm6.6$ & $[+40.7,\,+51.3]$ & 0.0008 / 0.0025 \\
\texttt{L7\_dcw}[K4096] $-$ \texttt{H3}[full] (NLL) & 0.3997 & 0.4086 & $-0.0089\pm0.0031$ & $[-0.0114,\,-0.0059]$ & 0.0106 / 0.0106 \\
\texttt{L7\_wonly}[K256] $-$ \texttt{H3}[K4096] (NLL) & 0.4153 & 0.4382 & $-0.0229\pm0.0037$ & $[-0.0257,\,-0.0197]$ & 0.0012 / 0.0025 \\
\bottomrule
\end{tabular}

\caption{All paired comparisons across the four independent \texttt{SeedSequence} seeds (30--33)
at 1.31B training tokens (Section~\ref{sec:results}). Differences are Arm~A minus Arm~B with
10,000-resample 95\% percentile-bootstrap intervals, two-sided paired $t$-test $p$-values, and
Holm-Bonferroni adjusted $p$-values within each family. Negative $\Delta$ favours Arm~A on NLL
(nats); positive $\Delta$ favours Arm~A on accuracy (pp).}
\label{tab:v2-tests}
\end{table}

\begin{table}[!htb]
\centering
\footnotesize
\begin{tabular}{@{}lrrrrrr@{}}
\toprule
Model & Seed 30 & Seed 31 & Seed 32 & Seed 33 & Mean $\pm$ SD & Train loss \\
\midrule
\texttt{H3} (3:1) & 0.4469 & 0.4408 & 0.4453 & 0.4443 & 0.4443$\pm$0.0026 & 0.1856 \\
\texttt{H7} (7:1) & 0.4638 & 0.4606 & 0.4653 & 0.4836 & 0.4683$\pm$0.0104 & 0.1889 \\
\texttt{H3\_static} & 0.4634 & 0.4576 & 0.4553 & 0.4530 & 0.4573$\pm$0.0045 & 0.1726 \\
\texttt{L7\_wonly} & 0.4317 & 0.4335 & 0.4343 & 0.4343 & 0.4335$\pm$0.0012 & 0.1776 \\
\texttt{L7\_dual\_canon} & 0.4417 & 0.4492 & 0.4410 & 0.4460 & 0.4445$\pm$0.0038 & 0.1543 \\
\texttt{L7\_dcw} & 0.4300 & 0.4301 & 0.4293 & 0.4295 & 0.4297$\pm$0.0004 & 0.1750 \\
\bottomrule
\end{tabular}

\caption{Per-seed 16k held-out NLL (32 fixed windows, 524,256 tokens) and mean final training loss
across all 24 runs of the 1.31B-token suite (Section~\ref{sec:v2-main}). Every seed of
\texttt{L7\_dcw} lies between 0.4293 and 0.4301.}
\label{tab:v2-seeds}
\end{table}

Table~\ref{tab:v2-tests} reports every paired test across the pre-registered five-arm suite
(T1--T3), the 4-seed \texttt{L7\_dcw} follow-up on the identical seeds 30--33, real coding
retrieval, and SnapKV complementarity (T4). Table~\ref{tab:v2-seeds} lists all 24 individual seed
losses alongside mean final training loss.

\subsection{Bounded-LRU, SnapKV, and hardware timing}
\label{app:v2-hw}

\begin{table}[!htb]
\centering
\footnotesize
\begin{tabular}{@{}lrrrrrr@{}}
\toprule
Model and memory policy & Attn KV & Slots & Total & 16k NLL & \texttt{ec16} & \texttt{mk16} \\
& (MiB) & (MiB) & (MiB) & (16 win) & (\%) & (\%) \\
\midrule
\texttt{H3} (3:1) (full KV) & 32.0 & 0.0 & 32.0 & 0.4086 & 56.1 & 48.8 \\
\texttt{H3} (3:1) (SnapKV K4096) & 9.5 & 0.0 & 9.5 & 0.4382 & 55.7 & 29.3 \\
\texttt{H3} (3:1) (SnapKV K2048) & 5.5 & 0.0 & 5.5 & 0.4695 & 54.9 & 21.1 \\
\texttt{H3} (3:1) (SnapKV K256) & 2.0 & 0.0 & 2.0 & 0.5131 & 54.9 & 16.1 \\
\texttt{H3\_static} (SnapKV K4096) & 9.5 & 0.0 & 9.5 & 0.4533 & 54.9 & 27.9 \\
\texttt{H7} (7:1) (SnapKV K4096) & 4.8 & 0.0 & 4.8 & 0.4696 & 54.0 & 22.7 \\
\texttt{L7\_wonly} (full KV) & 16.0 & 3.6 & 19.6 & 0.4001 & 78.3 & 59.9 \\
\texttt{L7\_wonly} (SnapKV K4096) & 4.8 & 3.6 & 8.4 & 0.4057 & 77.7 & 59.3 \\
\texttt{L7\_wonly} (SnapKV K256) & 1.0 & 3.6 & 4.6 & 0.4153 & 77.5 & 58.4 \\
\texttt{L7\_dual\_canon} (SnapKV K256) & 1.0 & 9.5 & 10.5 & 0.4194 & 82.6 & 75.1 \\
\texttt{L7\_dcw} (full KV) & 16.0 & 9.5 & 25.5 & 0.3965 & 82.5 & 75.5 \\
\texttt{L7\_dcw} (SnapKV K4096) & 4.8 & 9.5 & 14.3 & 0.3997 & 82.5 & 75.5 \\
\texttt{L7\_dcw} (SnapKV K256) & 1.0 & 9.5 & 10.5 & 0.4052 & 82.5 & 75.1 \\
\midrule
\texttt{L7\_wonly} (full KV + LRU $M{=}2048$) & 16.0 & 1.5 & 17.5 & 0.4205 & -- & -- \\
\texttt{L7\_wonly} (full KV + LRU $M{=}4096$) & 16.0 & 3.1 & 19.1 & 0.4058 & -- & -- \\
\texttt{L7\_dcw} (full KV + LRU $M{=}2048$) & 16.0 & 4.1 & 20.1 & 0.4184 & -- & -- \\
\texttt{L7\_dcw} (full KV + LRU $M{=}4096$) & 16.0 & 8.1 & 24.1 & 0.4021 & -- & -- \\
\bottomrule
\end{tabular}

\caption{Memory-bounded 16k evaluation on the shared 16-window subset ($n = 4$ seeds, bf16 MiB;
Figure~\ref{fig:v2-snapkv}). SnapKV retains $S = 256$ prefix sinks, $W = 512$ recent tokens, and
$K$ pooled salient tokens (kernel width 9). Bounded LRU caps each cue stream at $M$ slots via
4-way set-associative eviction.}
\label{tab:v2-lru-snap}
\end{table}

\begin{table}[!htb]
\centering
\footnotesize
\begin{tabular}{@{}lrrrr@{}}
\toprule
Model & 16k (ms / MiB) & 32k (ms / MiB) & 64k (ms / MiB) & Train (s/step) \\
\midrule
\texttt{H3} (3:1) & 15.3 / 678 & 23.8 / 865 & 65.8 / 1241 & 0.1044 \\
\texttt{H7} (7:1) & 15.6 / 674 & 20.1 / 862 & 51.4 / 1238 & 0.1060 \\
\texttt{H3\_static} & 19.1 / 1128 & 29.1 / 1386 & 76.4 / 1901 & 0.1240 \\
\texttt{L7\_wonly} & 25.7 / 745 & 25.5 / 1003 & 61.9 / 1516 & 0.1322 \\
\texttt{L7\_dual\_canon} & 27.9 / 1361 & 38.8 / 1712 & 90.6 / 2411 & 0.1661 \\
\texttt{L7\_dcw} & 32.2 / 848 & 38.4 / 1198 & 87.8 / 1895 & 0.1539 \\
\bottomrule
\end{tabular}

\caption{Single-GPU RTX~4090 prefill latency (ms), peak allocated VRAM (MiB) at 16k, 32k, and 64k
context (batch 1, bf16), and wall-clock training time (seconds per step across 80,000 steps).
Single-layer \texttt{L7\_wonly} prefills faster than \texttt{H3} at 64k (62 vs.\ 66~ms); dropping
the 33.6M static table cuts \texttt{L7\_dual\_canon}'s 64k peak VRAM by 516~MiB and speeds
training by 7.3\%.}
\label{tab:v2-prefill}
\end{table}

Table~\ref{tab:v2-lru-snap} gives the complete bounded-LRU and SnapKV figures behind
Figure~\ref{fig:v2-snapkv}. Table~\ref{tab:v2-prefill} reports single-GPU prefill latency, peak
VRAM from 16k to 64k tokens, and training step times across all six arms.

\subsection{Development learning-rate selection and attention-baseline ablation}
\label{app:wave-a}

\begin{table}[!htb]
\centering
\footnotesize
\setlength{\tabcolsep}{3.5pt}
\begin{tabular}{@{}lrrrrrrrr@{}}
\toprule
Model (164M sweep) & LR & $n$ & Params & 16k All & Far-Rep & Novel & \texttt{ec16} (JSON) & \texttt{mk16} \\
\midrule
\texttt{H3} & 2e-03 & 2 & 30.4M & 0.7258 & 0.6683 & 1.8115 & 50.9 (46.9) & 10.3 \\
\texttt{H3} & 4e-03 & 2 & 30.4M & 0.7330 & 0.6732 & 1.8288 & 51.4 (46.6) & 10.5 \\
\texttt{H3\_conv4} & 4e-03 & 2 & 30.4M & 0.7350 & 0.7455 & 1.8013 & 50.8 (44.3) & 10.2 \\
\texttt{H7} & 2e-03 & 2 & 30.4M & 0.7825 & 0.7929 & 1.8603 & 50.1 (45.8) & 12.8 \\
\texttt{H7} & 4e-03 & 2 & 30.4M & 0.9126 & 1.0766 & 1.9586 & 48.6 (43.0) & 7.9 \\
\texttt{H3\_static} & 2e-03 & 2 & 55.8M & 0.7639 & 0.7527 & 1.8466 & 52.1 (47.4) & 10.6 \\
\texttt{H3\_static} & 4e-03 & 2 & 55.8M & 0.8513 & 0.9651 & 1.8879 & 51.4 (46.9) & 7.6 \\
\texttt{H3\_static\_conv4} & 4e-03 & 1 & 55.8M & 0.7365 & 0.7718 & 1.7864 & 52.9 (47.4) & 12.3 \\
\texttt{L7} & 2e-03 & 2 & 55.9M & 0.5967 & 0.3299 & 1.6714 & 78.3 (66.7) & 60.3 \\
\texttt{L7} & 4e-03 & 2 & 55.9M & 0.6111 & 0.3389 & 1.7128 & 77.5 (66.4) & 60.9 \\
\texttt{L7\_conv4} & 2e-03 & 2 & 55.9M & 0.6089 & 0.3364 & 1.7062 & 76.4 (64.6) & 65.4 \\
\texttt{L7\_wonly} & 2e-03 & 2 & 30.7M & 0.5947 & 0.3309 & 1.6601 & 79.0 (68.2) & 61.9 \\
\texttt{L7\_wonly} & 4e-03 & 2 & 30.7M & 0.5994 & 0.3326 & 1.6758 & 77.0 (65.6) & 64.3 \\
\texttt{L7\_canon} & 2e-03 & 2 & 64.4M & 0.5885 & 0.3242 & 1.6468 & 81.6 (73.2) & 64.5 \\
\texttt{L7\_dual} & 2e-03 & 2 & 56.2M & 0.5756 & 0.3063 & 1.6251 & 79.3 (68.8) & 70.6 \\
\texttt{L7\_dual\_canon} & 2e-03 & 2 & 64.8M & 0.5707 & 0.3011 & 1.6157 & 81.0 (72.7) & 71.1 \\
\bottomrule
\end{tabular}

\caption{Complete 31-run development sweep (10,000 steps = 164M tokens, $L = 16{,}384$,
development seeds 0 and 1, exploratory). Standard RoPE + QK-norm (\texttt{attn\_conv=0})
outperforms depthwise-convolved attention (\texttt{attn\_conv=4}) on both \texttt{H3} (0.7258 vs.\
0.7350) and \texttt{L7} (0.5967 vs.\ 0.6089); $\mathrm{lr} = 2 \times 10^{-3}$ wins on all five
arms and removes $4 \times 10^{-3}$ outlier seeds.}
\label{tab:v2-wave-a}
\end{table}

Table~\ref{tab:v2-wave-a} documents every development run used to lock $\mathrm{lr} = 2 \times
10^{-3}$ and select the 1.31B-token candidate variant before confirmatory training launched. Under
standard RoPE + QK-norm attention, $\mathrm{lr} = 2 \times 10^{-3}$ achieved lower 2-seed mean
loss than $4 \times 10^{-3}$ on all five architectures (\texttt{H3}, \texttt{H7},
\texttt{H3\_static}, \texttt{L7}, and \texttt{L7\_wonly}) while removing the high-variance
$4 \times 10^{-3}$ outlier seeds (\texttt{H7} seed~1: 0.9777; \texttt{H3\_static} seed~0: 0.9909).
Comparing standard RoPE + QK-norm against depthwise-convolved attention (\texttt{attn\_conv=4}
with SiLU on attention values) confirms that standard RoPE + QK-norm is stronger on both
\texttt{H3} (0.7258 vs.\ 0.7350) and \texttt{L7} (0.5967 vs.\ 0.6089). At 164M tokens (before
multi-epoch overfitting), \texttt{L7\_dual\_canon} achieved the lowest development loss (0.5707
vs.\ 0.5967 for \texttt{L7}) and raised JSON-escaped \texttt{ec16} from 66.7\% to 72.7\%, which
selected it under the pre-registered development rule. Automated unit tests (78/78 passing) verify
exact float64 streaming parity ($< 10^{-12}$), zero future-token Jacobian leakage ($0.0$), SnapKV
parity, exact session-state accounting when writes are disabled, and JSON-escape invariance of
canonical byte cues.

\section{Additional scaling, placement-grid, and token-type ablations}
\label{app:v1-archive}

This appendix collects our supplementary scaling runs (up to 115.3M parameters), $A \times P$
placement grid, cue-length selection, quantization check, and decode-latency benchmark. These
supplementary experiments used depthwise-convolved attention (\texttt{attn\_conv=4}, without
QK-norm), a $2^{16}$-row static table, offset batch seeds $1000s + k$, and an earlier token-type
tagger (far exact repeats defined at match length $\ge 8$ and novel tokens as unseen in the window,
distinct from the 4-token threshold of Section~\ref{sec:setup}); all main-text conclusions rest on
the independent \texttt{SeedSequence} RoPE + QK-norm suite of Section~\ref{sec:results}.

\begin{table}[!htb]
\centering
\footnotesize
\setlength{\tabcolsep}{2.0pt}
\begin{tabular}{@{}lllcccccc@{}}
\toprule
& & Training & \multicolumn{2}{c}{Loss} & & & & \\
\cmidrule(lr){4-5}
Ours & Reference & tokens & ours & ref. & $\Delta$ & $\Delta<0$ & $p_{\mathrm{Holm}}$ & $\Delta$, cache \\
\midrule
\multicolumn{9}{@{}l}{\emph{GDN with \ingram{} and no softmax attention, against 3:1 hybrids}} \\
$8\times256$ (56.0M) & $8\times256$ (30.4M) & 164M & $0.607$ & $0.749$ & $-0.142$ & 8/8 & $0.012$ & $-0.046$ \\
 &  &  &  &  & {\scriptsize [$-0.166$, $-0.127$]} &  &  & {\scriptsize [$-0.054$, $-0.042$]} \\
$8\times256$ (56.0M) & $12\times384$ (54.2M) & 164M & $0.607$ & $0.709$ & $-0.102$ & 8/8 & $0.008$ & $-0.023$ \\
 &  &  &  &  & {\scriptsize [$-0.113$, $-0.092$]} &  &  & {\scriptsize [$-0.028$, $-0.018$]} \\
$8\times256$ (56.0M) & $8\times256$ + table (55.8M) & 164M & $0.607$ & $0.745$ & $-0.137$ & 8/8 & $0.016$ & $-0.042$ \\
 &  &  &  &  & {\scriptsize [$-0.179$, $-0.104$]} &  &  & {\scriptsize [$-0.056$, $-0.030$]} \\
$12\times384$ (80.3M) & $12\times384$ (54.2M) & 164M & $0.582$ & $0.709$ & $-0.127$ & 8/8 & $0.016$ & $-0.044$ \\
 &  &  &  &  & {\scriptsize [$-0.137$, $-0.118$]} &  &  & {\scriptsize [$-0.049$, $-0.040$]} \\
$16\times512$ (115.3M) & $16\times512$ (88.4M) & 328M & $0.503$ & $0.561$ & $-0.058$ & 4/4 & n/a & $-0.021$ \\
 &  &  &  &  & {\scriptsize [$-0.080$, $-0.040$]} &  &  & {\scriptsize [$-0.033$, $-0.012$]} \\
$8\times256$ (56.0M) & $8\times256$ (30.4M) & 328M & $0.550$ & $0.622$ & $-0.072$ & 8/8 & $0.016$ & $-0.024$ \\
 &  &  &  &  & {\scriptsize [$-0.085$, $-0.061$]} &  &  & {\scriptsize [$-0.031$, $-0.018$]} \\
$8\times256$ (56.0M) & $8\times256$ (30.4M) & 164M/328M & $0.607$ & $0.622$ & $-0.015$ & 6/8 & $0.039$ & $+0.026$ \\
 &  &  &  &  & {\scriptsize [$-0.028$, $-0.003$]} &  &  & {\scriptsize [$+0.020$, $+0.032$]} \\
\addlinespace
\multicolumn{9}{@{}l}{\emph{7:1 hybrid with \ingram{}, against hybrids without it}} \\
$8\times256$ (55.9M) & 3:1, $8\times256$ (30.4M) & 1.31B & $0.448$ & $0.510$ & $-0.063$ & 8/8 & $0.008$ & $-0.036$ \\
 &  &  &  &  & {\scriptsize [$-0.071$, $-0.054$]} &  &  & {\scriptsize [$-0.042$, $-0.031$]} \\
$8\times256$ (55.9M) & 7:1, $8\times256$ (30.4M) & 1.31B & $0.448$ & $0.508$ & $-0.060$ & 8/8 & $0.008$ & $-0.034$ \\
 &  &  &  &  & {\scriptsize [$-0.067$, $-0.055$]} &  &  & {\scriptsize [$-0.039$, $-0.031$]} \\
\bottomrule
\end{tabular}

\caption{Supplementary scaling and cache-interpolation comparisons at 16k context on seeds 20--27
($n = 8$; $n = 4$ at $16\times512$) under the depthwise-convolved attention configuration with a
$2^{16}$-row static table. \ingram{} gains persist at 12$\times$384 (80.3M vs.\ 54.2M,
$\Delta = -0.127$) and 16$\times$512 (115.3M vs.\ 88.4M, $\Delta = -0.058$), and persist when an
inference-time n-gram cache is interpolated into both models.}
\label{tab:confirm}
\end{table}

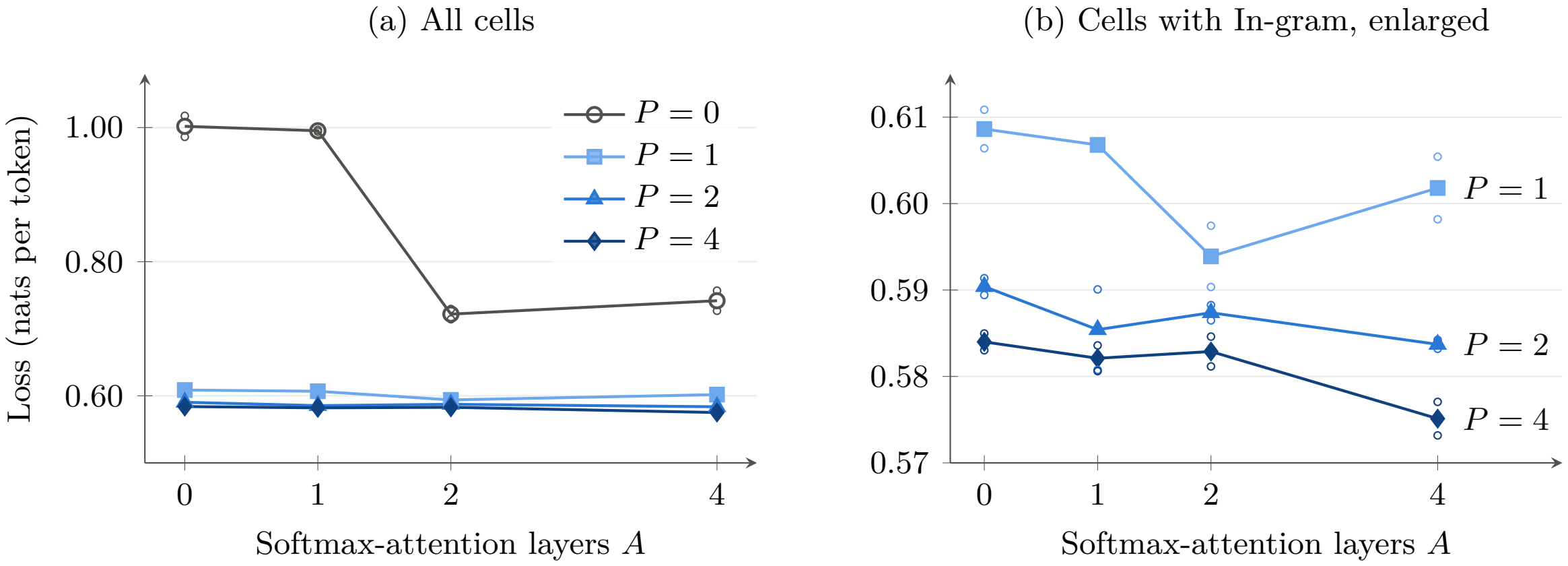
\begin{figure}[!htb]
\centering
\begin{tikzpicture}
\begin{groupplot}[
  group style={group size=2 by 1, horizontal sep=1.9cm},
  width=0.46\textwidth, height=5.4cm,
  xlabel={Softmax-attention layers $A$}, xtick={0,1,2,4}, xmin=-0.3, xmax=4.3,
  axis lines=left, axis line style={mute}, tick style={mute},
  ymajorgrids, grid style={black!8},
  tick label style={font=\footnotesize}, label style={font=\footnotesize},
  title style={font=\footnotesize},
  yticklabel style={/pgf/number format/fixed, /pgf/number format/precision=2, /pgf/number format/zerofill},
  legend style={font=\footnotesize, draw=none, fill=white, fill opacity=0.8, text opacity=1},
  legend cell align=left,
]
\nextgroupplot[title={(a) All cells}, ylabel={Loss (nats per token)}, ymin=0.5, ymax=1.08,
  legend pos=north east]
\addplot[mute, thick, mark=o, mark size=2pt] table[x=A, y=P0]{generated/grid.dat};
\addlegendentry{$P=0$}
\addplot[ramp1, thick, mark=square*, mark size=1.8pt] table[x=A, y=P1]{generated/grid.dat};
\addlegendentry{$P=1$}
\addplot[ramp2, thick, mark=triangle*, mark size=2.2pt] table[x=A, y=P2]{generated/grid.dat};
\addlegendentry{$P=2$}
\addplot[ramp3, thick, mark=diamond*, mark size=2.2pt] table[x=A, y=P4]{generated/grid.dat};
\addlegendentry{$P=4$}
\addplot[mute, only marks, mark=o, mark size=1pt, forget plot] table[x=A, y=P0s0]{generated/grid.dat};
\addplot[mute, only marks, mark=o, mark size=1pt, forget plot] table[x=A, y=P0s1]{generated/grid.dat};

\nextgroupplot[title={(b) Cells with \ingram{}, enlarged}, ymin=0.570, ymax=0.615,
  ytick={0.57,0.58,0.59,0.60,0.61}, xmax=5.1, clip=false]
\addplot[ramp1, thick, mark=square*, mark size=1.8pt] table[x=A, y=P1]{generated/grid.dat}
  node[pos=1, right=3pt, font=\footnotesize, text=ink] {$P=1$};
\addplot[ramp2, thick, mark=triangle*, mark size=2.2pt] table[x=A, y=P2]{generated/grid.dat}
  node[pos=1, right=3pt, font=\footnotesize, text=ink] {$P=2$};
\addplot[ramp3, thick, mark=diamond*, mark size=2.2pt] table[x=A, y=P4]{generated/grid.dat}
  node[pos=1, right=3pt, font=\footnotesize, text=ink] {$P=4$};
\foreach \c/\k in {ramp1/P1, ramp2/P2, ramp3/P4} {
  \edef\tmp{\noexpand\addplot[\c, only marks, mark=o, mark size=1pt, forget plot] table[x=A, y=\k s0]{generated/grid.dat};
            \noexpand\addplot[\c, only marks, mark=o, mark size=1pt, forget plot] table[x=A, y=\k s1]{generated/grid.dat};}
  \tmp
}
\end{groupplot}
\end{tikzpicture}
\caption{Exploratory placement grid (seeds 0 and 1, 164M tokens, \texttt{attn\_conv=4}): 16k loss
against softmax-attention layer count $A \in \{0, 1, 2, 4\}$ for $P \in \{0, 1, 2, 4\}$ \ingram{}
placements. Without \ingram{} ($P = 0$) loss drops from 1.002 to 0.722 from $A = 0$ to $A = 2$;
with $P = 1$ all four attention counts lie between 0.594 and 0.609.}
\label{fig:grid}
\end{figure}

\begin{table}[!htb]
\centering
\footnotesize
\setlength{\tabcolsep}{4pt}
\begin{tabular}{@{}lrcccc@{}}
\toprule
Token type & \% & $P=0$ & $P=1$ & $P=2$ & $P=4$ \\
\midrule
All tokens & 100.0 & $+0.280$ & $+0.015$ & $+0.003$ & $+0.001$ \\
 &  & {\scriptsize [$+0.215$, $+0.344$]} & {\scriptsize [$+0.010$, $+0.020$]} & {\scriptsize [$+0.001$, $+0.005$]} & {\scriptsize [$-0.001$, $+0.003$]} \\
\midrule
Exact repeat, far & 16.4 & $+0.646$ & $+0.000$ & $-0.003$ & $-0.001$ \\
 &  & {\scriptsize [$+0.527$, $+0.773$]} & {\scriptsize [$-0.003$, $+0.003$]} & {\scriptsize [$-0.006$, $+0.000$]} & {\scriptsize [$-0.002$, $+0.001$]} \\
Exact repeat, near & 45.2 & $+0.169$ & $+0.001$ & $-0.001$ & $-0.001$ \\
 &  & {\scriptsize [$+0.105$, $+0.255$]} & {\scriptsize [$-0.001$, $+0.002$]} & {\scriptsize [$-0.002$, $+0.001$]} & {\scriptsize [$-0.004$, $+0.000$]} \\
Consistent cue & 12.1 & $+0.465$ & $+0.002$ & $-0.001$ & $-0.001$ \\
 &  & {\scriptsize [$+0.412$, $+0.521$]} & {\scriptsize [$-0.002$, $+0.005$]} & {\scriptsize [$-0.004$, $+0.002$]} & {\scriptsize [$-0.004$, $+0.001$]} \\
Latest value & 2.3 & $+0.262$ & $+0.006$ & $-0.004$ & $-0.005$ \\
 &  & {\scriptsize [$+0.191$, $+0.349$]} & {\scriptsize [$-0.006$, $+0.018$]} & {\scriptsize [$-0.011$, $+0.003$]} & {\scriptsize [$-0.015$, $+0.005$]} \\
Older value & 2.1 & $+0.261$ & $+0.053$ & $+0.012$ & $+0.016$ \\
 &  & {\scriptsize [$+0.209$, $+0.314$]} & {\scriptsize [$+0.036$, $+0.073$]} & {\scriptsize [$-0.004$, $+0.025$]} & {\scriptsize [$+0.003$, $+0.029$]} \\
Novel token & 5.4 & $+0.016$ & $-0.009$ & $+0.008$ & $-0.007$ \\
 &  & {\scriptsize [$-0.001$, $+0.032$]} & {\scriptsize [$-0.021$, $+0.003$]} & {\scriptsize [$-0.001$, $+0.019$]} & {\scriptsize [$-0.017$, $+0.002$]} \\
No match & 5.4 & $+0.048$ & $+0.053$ & $+0.019$ & $+0.013$ \\
 &  & {\scriptsize [$+0.035$, $+0.061$]} & {\scriptsize [$+0.026$, $+0.099$]} & {\scriptsize [$+0.004$, $+0.040$]} & {\scriptsize [$+0.005$, $+0.021$]} \\
Near-duplicate line, far & 3.7 & $+0.261$ & $+0.011$ & $+0.001$ & $+0.003$ \\
 &  & {\scriptsize [$+0.193$, $+0.335$]} & {\scriptsize [$+0.003$, $+0.020$]} & {\scriptsize [$-0.007$, $+0.009$]} & {\scriptsize [$-0.001$, $+0.008$]} \\
Closing bracket, far & 0.1 & $+0.628$ & $+0.074$ & $-0.034$ & $+0.117$ \\
 &  & {\scriptsize [$+0.327$, $+0.963$]} & {\scriptsize [$-0.088$, $+0.273$]} & {\scriptsize [$-0.123$, $+0.055$]} & {\scriptsize [$-0.048$, $+0.288$]} \\
Next integer & 1.0 & $+0.048$ & $+0.004$ & $-0.002$ & $-0.008$ \\
 &  & {\scriptsize [$+0.012$, $+0.091$]} & {\scriptsize [$-0.007$, $+0.016$]} & {\scriptsize [$-0.013$, $+0.008$]} & {\scriptsize [$-0.014$, $-0.002$]} \\
Format & 4.7 & $+0.055$ & $+0.041$ & $+0.012$ & $+0.005$ \\
 &  & {\scriptsize [$+0.041$, $+0.070$]} & {\scriptsize [$+0.013$, $+0.102$]} & {\scriptsize [$+0.000$, $+0.036$]} & {\scriptsize [$-0.002$, $+0.013$]} \\
\bottomrule
\end{tabular}

\caption{Exploratory token-type cost of removing both softmax-attention layers, $C(P) = L(A{=}0, P) -
L(A{=}2, P)$ in nats per token, by placement count $P$ (seeds 0 and 1, 164M tokens, 95\% bootstrap
intervals over 32 windows). Far exact repeats drop from $+0.646$ at $P = 0$ to $0.000$ at $P = 1$;
induction share of far attention on the 3:1 cells simultaneously drops from 0.233 ($P = 0$) to
0.136 ($P = 1$, Table~\ref{tab:a4}).}
\label{tab:a3}
\end{table}

\begin{table}[!htb]
\centering
\small
\begin{tabular}{@{}llcccc@{}}
\toprule
& & \multicolumn{3}{c}{Induction share of far attention} & Far attention \\
\cmidrule(lr){3-5}
& & seed 0 & seed 1 & mean & mass (mean) \\
\midrule
$A=2$ & $P=0$ & $0.235$ & $0.231$ & $0.233$ & $0.588$ \\
$A=2$ & $P=1$ & $0.135$ & $0.136$ & $0.136$ & $0.483$ \\
$A=2$ & $P=2$ & $0.157$ & $0.206$ & $0.181$ & $0.471$ \\
$A=2$ & $P=4$ & $0.238$ & $0.110$ & $0.174$ & $0.530$ \\
\midrule
$A=4$ & $P=0$ & $0.245$ & $0.178$ & $0.211$ & $0.500$ \\
$A=4$ & $P=1$ & $0.104$ & $0.205$ & $0.154$ & $0.445$ \\
$A=4$ & $P=2$ & $0.160$ & $0.139$ & $0.150$ & $0.392$ \\
$A=4$ & $P=4$ & $0.072$ & $0.146$ & $0.109$ & $0.420$ \\
\bottomrule
\end{tabular}

\caption{Induction share of far attention on the placement grid (fraction of attention mass on
keys $> 512$ tokens back landing immediately after an earlier bigram match; seeds 0 and 1,
exploratory).}
\label{tab:a4}
\end{table}

\begin{table}[!htb]
\centering
\small
\begin{tabular}{@{}lccccc@{}}
\toprule
Cue lengths $N$ & Parameters & Seed 0 & Seed 1 & Mean & Mean with cache \\
\midrule
1, 2, 3, 4, 5 & 51.7M & 0.6349 & 0.6316 & $0.633$ & $0.595$ \\
1, 2, 3, 4, 5, 8 & 56.0M & 0.6237 & 0.6217 & $0.623$ & $0.592$ \\
1, 2, 3, 5, 8 & 51.7M & 0.6243 & 0.6244 & $0.624$ & $0.593$ \\
1, 2, 4, 8, 16 & 51.7M & 0.6161 & 0.6124 & $0.614$ & $0.586$ \\
1, 2, 3, 5, 8, 16 & 56.0M & 0.6111 & 0.6112 & $0.611$ & $0.583$ \\
1, 2, 4, 8, 16, 32 & 56.0M & 0.6102 & 0.6020 & $0.606$ & $0.579$ \\
\bottomrule
\end{tabular}

\caption{Cue-set selection on GDN with \ingram{} ($P = 1$, 8$\times$256, 164M tokens, seeds 0 and
1, exploratory). Extending cues from $\{1..5\}$ to $\{1, 2, 4, 8, 16, 32\}$ lowered 16k loss from
0.633 to 0.606 (confirmed on seeds 20--27: $\Delta = -0.025$, $p_{\mathrm{Holm}} = 0.012$).}
\label{tab:cues}
\end{table}

\section{Quantization, generation, and decode benchmark}
\label{app:other}

On checkpoints from seeds 0 and 1 (cue lengths 1 to 5, exploratory), round-to-nearest 4-bit quantization of
\ingram{} slot states at each read changes 16k loss by at most $+0.0005$ nats (writes remain in
fp32), and 4-bit static table rows change loss by $+0.0001$ nats. Quantizing linear weights to 4
bits (8-bit embeddings and head) costs $+0.002$ to $+0.003$ nats with \ingram{} against $+0.009$
to $+0.010$ for the 3:1 hybrid; per-token 4-bit KV quantization without per-channel scaling costs
$+0.064$ to $+0.350$ nats on the hybrid. On 32 prompts of 4,096 tokens (256 sampled tokens,
temperature 1), periodic looping occurs in 7 to 9 of 32 prompts across all models (matching the 7
of 32 rate of reference continuations), with no detectable increase from \ingram{}.

Timed token-by-token on an RTX~4090 (batch 1, 4-block width-256 models, 256 decoded tokens after
prefills from 4,096 to 1,048,576 tokens on WikiText-103), GDN took 4.91 and 4.90~ms per token at
4k and 1M tokens, GDN with an earlier 10-stream \ingram{} prototype took 6.22 and 6.26~ms per
token (constant $+1.3$ to $+1.4$~ms overhead independent of context length), a 1-attention hybrid
rose from 4.78 to 5.79~ms, and a 4-attention Transformer rose from 4.06 to 5.97~ms.

Across the 704 held-out trajectories of Figure~\ref{fig:state}, written slots per token range from
1.19 to 4.06 at 16,384 tokens and from 0.55 to 2.02 across the 134 trajectories reaching 131,072
tokens; cue length 32 accounts for 0.82 slots per token at 16k while cue length 1 accounts for
0.10.

\section{Compute ledger}
\label{app:compute}

Every main-text training and evaluation run used one rented NVIDIA RTX~4090 (24~GB VRAM) on
Vast.ai orchestrated via Rhombic (\url{https://rhombic.space}). All 64 valid runs across 19
campaigns settled for \$39.47 total: \$6.36 for the 31 development runs (10,000 steps each),
\$0.95 for the 9 GDN SimHash runs (5,000 steps at $L = 4{,}096$), \$25.95 for the 20
pre-registered 1.31B-token runs (80,000 steps plus full 16k/32k/64k retrieval, bounded-LRU, and
SnapKV suites; 3.0 to 4.1 hours per run), and \$6.20 for the 4-seed \texttt{L7\_dcw} 1.31B-token
follow-up. All 24 final 1.31B-token checkpoints are archived in the Rhombic Artifact Store. The
supplementary scaling and placement-grid runs of Appendix~\ref{app:v1-archive} accounted for an
additional \$213 across 534 logged runs. Data preparation, corpus repeat statistics, and
statistical analyses ran on CPUs.

\section{Use of AI tools}
\label{app:ai}

The author proposed the method, the research questions, and the framing of this paper, decided
which experiments to run, reviewed all results and prose, and takes full responsibility for the
content. AI coding assistants wrote implementation and analysis code under the author's direction,
launched and monitored training runs, and assisted in drafting text and figures. Three controls
limit errors from this workflow: pre-registration files were committed before confirmatory runs
launched, all numbers in tables and figures are generated programmatically from run logs, and
descriptions of closely related papers were verified against their full texts.

\end{document}